# WindBench: Benchmarking Multistep Wind-Energy Calculations and Condition Dilution in Large Language Models

Hailong Qu[†], Xinzhuo Li[†], Chang Qu, Yihan Chen, Yabin Zhang, Chengwei Li, Zhaolin Gu[*], Zhongke Qu[*]

† These authors contributed equally. * Corresponding authors: guzhaoln@mail.xjtu.edu.cn, quzhongke@stu.xjtu.edu.cn

ttanddd.github.io/WindBench · github.com/TTANDDD/WindBench

## Abstract

Evaluations of large language models (LLMs) in wind energy have focused primarily on domain knowledge and document retrieval, leaving multistep numerical calculation without a unified closed-book benchmark with independently verifiable results. How attention allocated to numerical conditions specified in an engineering problem evolves over a long reasoning trace also remains unclear. Here, WindBench was developed to assess whether LLMs can apply multiple given parameters across multistep wind energy calculations. The benchmark comprises 1,000 items spanning 10 wind energy subdomains, including 875 multistep calculation items supplied with prescribed operating parameters and independently recomputed reference values. Responses are required in specified units and graded against prespecified relative tolerances. Across 7 frontier models and 3 small open-source models, accuracy generally decreased as the number of given numerical conditions increased, and 5 frontier models with extended reasoning traces generated longer outputs on incorrect attempts than on correct ones. When 248 Qwen3-8B reasoning traces were replayed, attention to the numerical values in the prompt declined progressively along the trace: the median ratio of attention per condition token in the final 1,000 tokens to that in the first 1,000 tokens was 8.55%. Across 60 traces analysed for numerical repetition, mean total attention directed to earlier copies of a value written in the trace was 18.4 times that directed to the original value in the prompt. This progressive decline in attention to the original prompt conditions is termed condition dilution, for which an asymptotic inverse-context-length upper bound on softmax attention is derived under bounded attention scores. Together, the theoretical bound and trace-replay measurements provide a testable hypothesis for error propagation in long engineering calculations.

*Keywords:* large language models, wind energy engineering, benchmark, reasoning length, attention, condition dilution

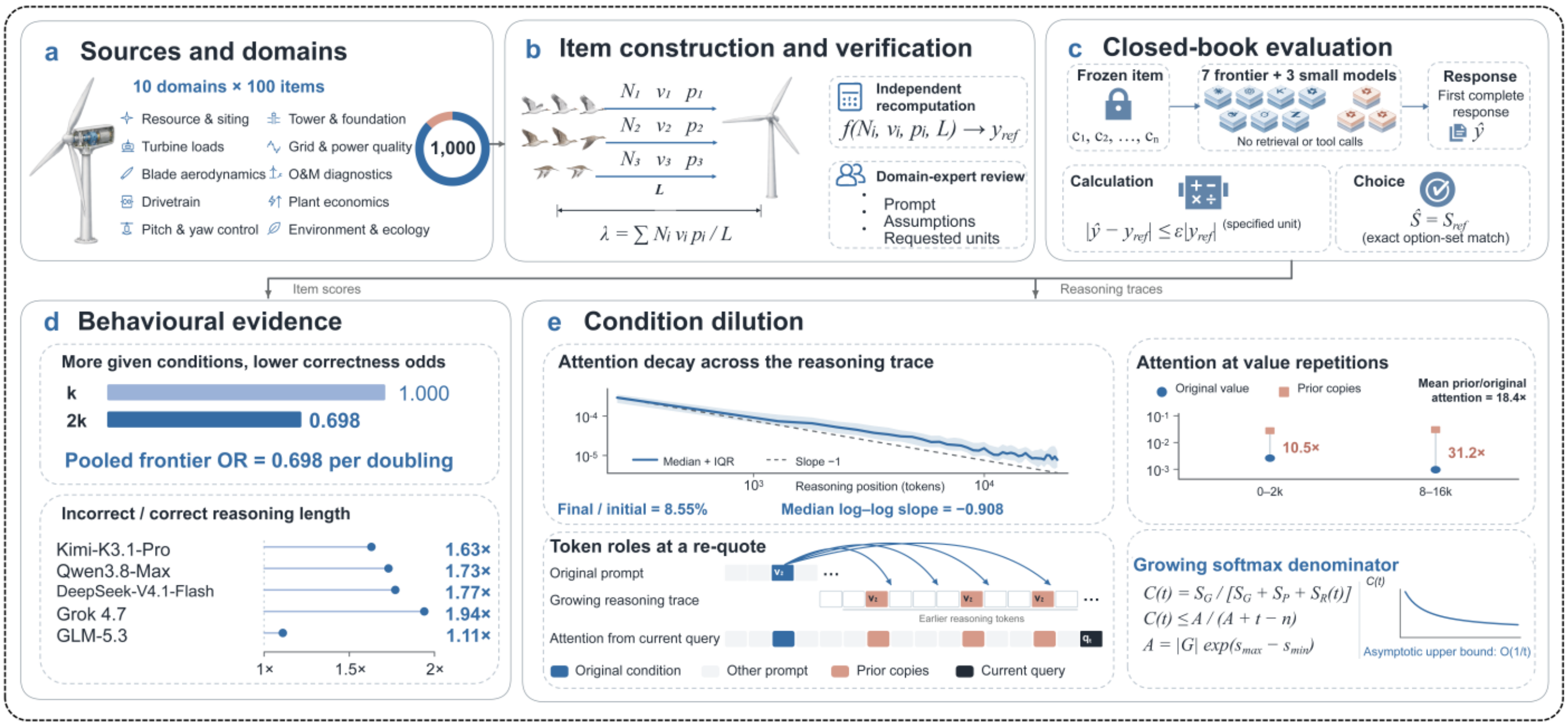

**Fig. 1.** Graphical abstract

## 1 Introduction

Multistep numerical calculations are central to energy-yield estimation, turbine-load and damping verification, condition monitoring and control-system design in wind energy engineering [1–4]. As large language models (LLMs) are increasingly applied to power-system analysis and wind-turbine operation and maintenance (O&M), their reliability in executing such calculations requires quantitative evaluation [5–7]. When several operating parameters are specified in an engineering problem, the appropriate values must be selected and applied at each intermediate step to obtain an independently verifiable result.

Existing benchmarks provide limited coverage of this capability. GPQA, MMLU-Pro and SuperGPQA employ multiple-choice questions to evaluate graduate-level knowledge and reasoning across academic disciplines [8–10], whereas GSM8K and MATH assess general mathematical problem-solving [11,12]. WeQA evaluates retrieval-augmented question answering (QA) over wind energy environmental documents, whereas ElecBench assesses domain knowledge and operational scenarios in electric power systems [13,14]. Although numerical problem-solving and engineering modelling are included in SciBench, EngiBench, CFDLLMBench and TrussTutor-Bench [15–18], multistep calculations across wind energy subdomains still lack a unified closed-book benchmark in which answers are derived solely from stated operating conditions, graded against independently recomputed reference values and stratified across a wide range of parameter counts.

Chain-of-thought prompting and reinforcement-learned reasoning models have substantially expanded multi-step derivation capacity [19–22], yet prior studies indicate that the relationship between reasoning length and accuracy varies across tasks [23–25], while premise ordering, token position and context length strongly influence the retrieval of earlier information [26–30]. During a multistep engineering calculation, each generated derivation step is appended to the active context. As the reasoning trace lengthens, the current calculation step becomes increasingly separated from the original numerical inputs in the prompt, whereas intermediate copies written within the trace remain closer in context. Direct measurements of how attention is distributed between original prompt parameters and their subsequent trace copies during parameter-intensive engineering calculations remain scarce.

To address these gaps, WindBench was constructed to evaluate multistep numerical calculation in wind energy engineering under closed-book conditions. WindBench covers 10 wind energy subdomains with 100 items each, comprising 875 calculation items and 125 choice items. Calculation items were derived from open-source wind energy engineering software and documentation, peer-reviewed articles and university course materials, with input parameters specified as hypothetical operating conditions and reference solutions recomputed using independent verification scripts. Each calculation item requires a single numerical answer in a prescribed unit and is scored by relative error against the reference value, enabling consistent item-level comparisons across models, subdomains, item formats and condition counts.

Multistep calculation errors across 10 LLMs were analysed on WindBench, and attention replay was performed to quantify changes in attention to prompt conditions during reasoning. Errors occurred more frequently on items with higher numbers of numerical conditions, and distinct models frequently converged on identical incorrect values. Among the 5 frontier models producing extended reasoning outputs, incorrect responses were systematically longer than correct ones. When prompts and previously generated Qwen3-8B reasoning traces were replayed in their original token order, attention allocated to prompt numerical values decayed along the trace, and substantially greater attention was directed to earlier trace copies than to the original prompt value whenever a parameter was rewritten. This decline in attention to original prompt conditions is termed condition dilution and is characterised analytically via an upper bound on softmax attention under bounded scores, suggesting how early copying or intermediate arithmetic deviations can propagate to final calculation errors.

# 2 Results

## *2.1 Composition of the WindBench test set*

WindBench was compiled from 356 public sources, including source code and technical documentation for open-source wind energy software—such as OpenFAST, the Reference OpenSource Controller (ROSCO) and the Wind-Plant Integrated System Design and Engineering Model (WISDEM)—together with journal articles and university course notes. Each item is paired with a documented source rule, a verified reference solution and explicit grading criteria. Reference values for calculation items were recomputed via independent scripts, whereas choice items are supported directly by source passages. All evaluations are conducted under closed-book settings with external retrieval and tool execution disabled. The benchmark construction and evaluation workflow is summarised in Fig. 2.

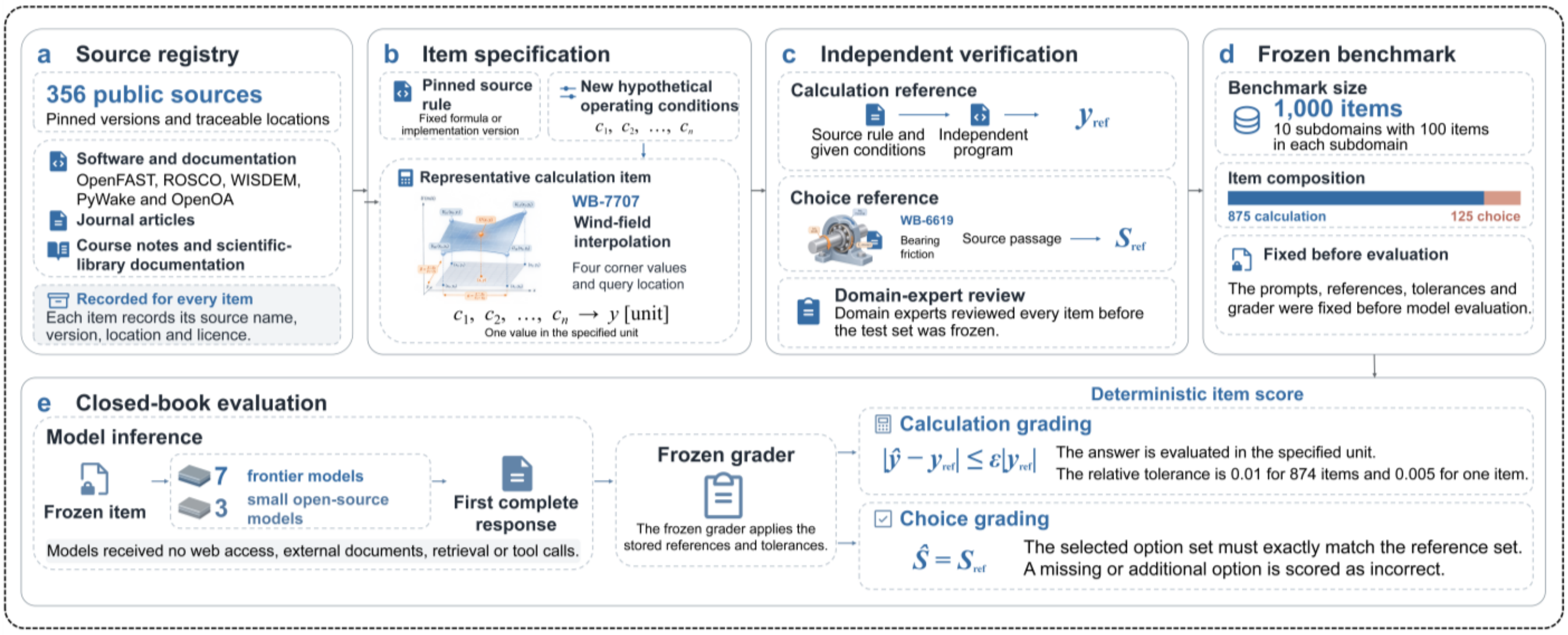

**Fig. 2.** Construction and evaluation of WindBench. a, Items were compiled from 356 traceable public sources. b, Each calculation item specifies the operating conditions and requires a single numerical value in a prescribed unit. c, Reference values were recomputed by independent scripts, and all items were reviewed by domain experts. d, The frozen test set comprises 10 subdomains of 100 items each, totalling 875 calculation items and 125 choice items. e, Seven frontier models and three small open-source models were evaluated under closed-book conditions without retrieval or external tools, with calculations graded by prescribed unit and relative tolerance.

Each of the 10 subdomains contains 100 items, allowing direct comparison of accuracies across subdomains (Fig. 3a). The benchmark comprises 875 calculation items (87.5%), 93 multiple-response choice items (labelled multiple choice in Fig. 3a) and 32 single-response choice items (labelled single choice in Fig. 3a). For calculation items, a numerical value is parsed in the prescribed unit and scored as correct only if its relative error lies within the prespecified tolerance (1% for 874 items and 0.5% for 1 item). For choice items, all correct options must be selected without extra or omitted options. Grading by numerical tolerance eliminates option-elimination strategies and directly evaluates end-to-end numerical accuracy.

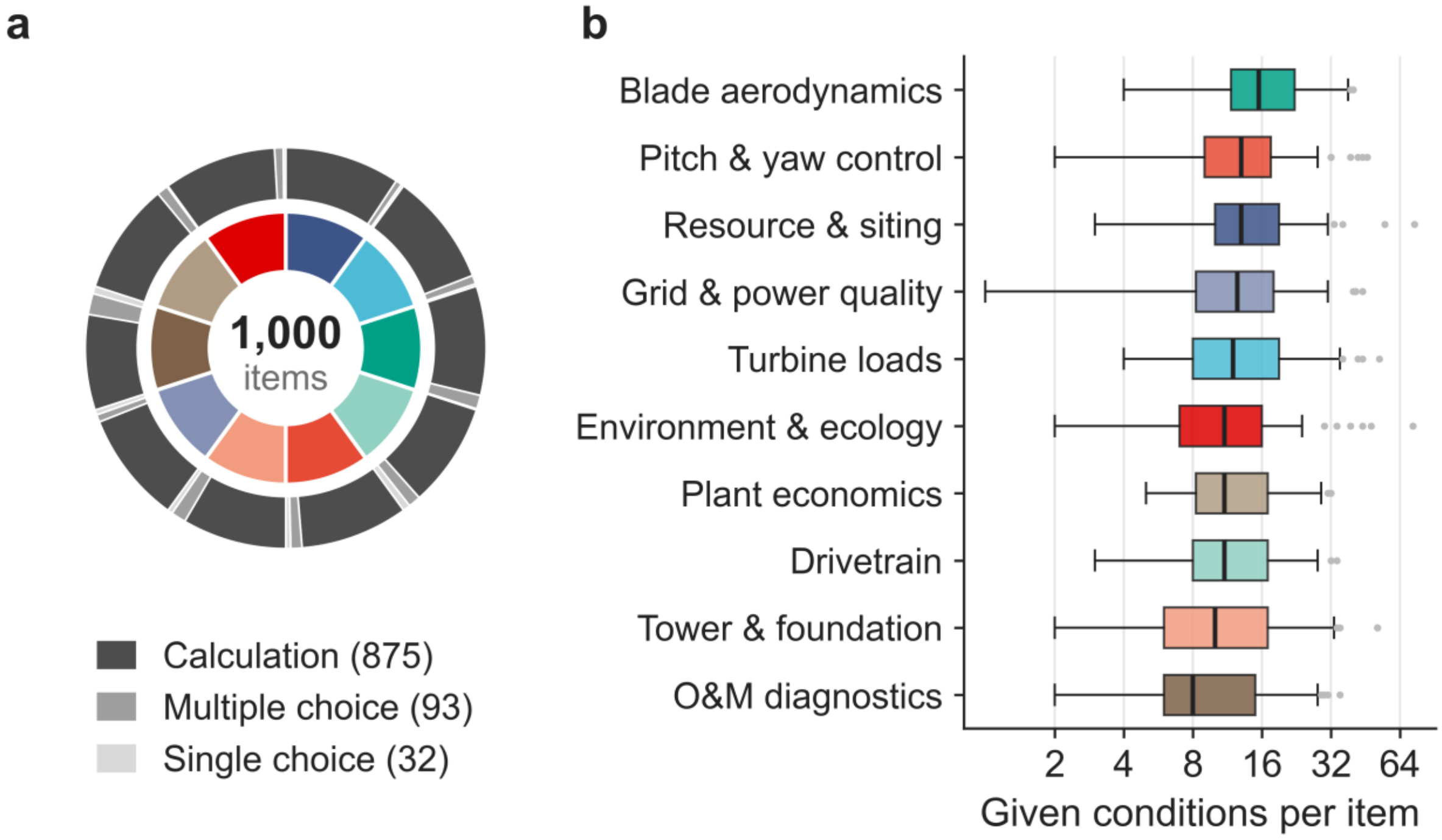

**Fig. 3.** Composition of the WindBench test set. a, Inner ring: 10 subdomains of 100 items each; outer ring: item formats (multiple choice and single choice denote multiple-response and single-response choice items, respectively). b, Distribution of given condition counts across calculation items by subdomain, ordered by median count. Boxes span the interquartile range (IQR) and vertical lines mark medians. Shortened subdomain labels denote wind resource assessment and siting (Resource & siting), grid integration and power quality (Grid & power quality), wind farm economics (Plant economics), drivetrains (Drivetrain), towers and foundations (Tower & foundation), and operation and maintenance diagnostics (O&M diagnostics).

Unlike existing general-science and energy-domain benchmarks summarised in Table 1, which rely primarily on option matching or LLM-based judging, WindBench focuses on parameter-intensive numerical calculations graded against strict relative tolerances across 10 engineering subdomains.

**Table 1.**
WindBench and existing benchmarks

| Benchmark | Domain | Items | Main format | Grading |
| --- | --- | --- | --- | --- |
| GPQA [8] | Biology, physics, chemistry | 448 | Choice | Option matching |
| MMLU-Pro [9] | 14 disciplines | 12,032 | One of 10 options | Option matching |
| SuperGPQA [10] | 285 disciplines | 26,529 | Choice | Option matching |
| HLE [31] | Dozens of disciplines | 2,500 | Short answer and choice | Model judge |
| ChemBench [32] | Chemistry | 2,788 | Choice and open answer | Rule-based parsing with model fallback |
| SciBench [15] | University chemistry, physics and mathematics | 869 | Open numerical answer | Numerical comparison |
| EngiBench [16] | Three engineering areas | 1,760 | Calculation and modelling | Reference answers and rubrics |
| WeQA [13] | Wind energy environmental assessment documents | 2,072 | Retrieval-augmented QA | Model judge |
| ElecBench [14] | Electric power | 34,030 | Knowledge and operational scenarios | — |
| WindBench (this study) | 10 wind energy engineering subdomains | 1,000 | Calculation (87.5%) and choice | Numerical tolerance (typically 1%) |

Note. Item counts correspond to the primary evaluation set reported by each source. HLE denotes Humanity's Last Exam, and QA denotes question answering. EngiBench counts are summed across three engineering disciplines. ElecBench aggregates entries across 24 datasets without a uniform grading breakdown.

In WindBench, given conditions are defined as distinct numerical values specified in a calculation prompt, and condition count is defined as their number, excluding the integers 0, 1, 2 and 3, which typically appear as indices or simple multipliers. In item WB-8842, for example, the given conditions comprise the length of a bird migration corridor, flight speeds for three bird classes, their instantaneous abundances and class proportions, and turbine collision probabilities for each class, with the expected hourly collision count requested. Transit times must first be obtained from flight speeds to convert instantaneous composition into flux composition before multiplying by collision probabilities; substituting instantaneous composition directly yields roughly half the true value. Choice items primarily assess comprehension of physical models and software rules: item WB-6619, for instance, evaluates five statements regarding bearing friction torque extrapolation and rotational power loss in the Modelica Standard Library. Across all calculation items, the median condition count is 12, with an IQR of 8–18 and a maximum of 74 (Fig. 3b), ranging from a lowest subdomain median of 8 in O&M diagnostics to 15.5 in blade aerodynamics. The test set thus spans compact textbook-scale problems and system-level engineering calculations involving dozens of inputs.

### *2.2 Gaps in calculation accuracy across models*

Seven frontier models and three small open-source models were evaluated under identical prompts and grading rules. Frontier models were queried via provider application programming interfaces (APIs) at maximum or near-maximum reasoning effort, whereas official untuned releases of the three small open-source models were executed locally in thinking mode (Section 5.3). Each item was scored using the first complete response.

Overall accuracy differed markedly across models (Fig. 4a and Table 2). Claude Opus 5.5

achieved the highest accuracy at 92.7%, while the remaining 6 frontier models scored between 74.3% and 89.6%. Substantially lower accuracies were recorded for the small open-source models: 40.8% for Qwen3.5-9B, 31.3% for Qwen3.5-4B and 22.1% for Qwen3-8B, leaving a gap of 33.5 percentage points between the lowest-scoring frontier model and the strongest small open-source model. Half-widths of the 95% confidence intervals (CIs) ranged from 1.5 to 3.1 percentage points. In two-sided exact McNemar paired tests between rank-adjacent models (Table 3), 7 of 9 pairs differed significantly at $p < 0.01$, whereas differences between Qwen3.8-Max and DeepSeek-V4.1-Flash ($p = 0.417$) and between Grok 4.7 and GLM-5.3 ($p = 0.275$) were not statistically significant.

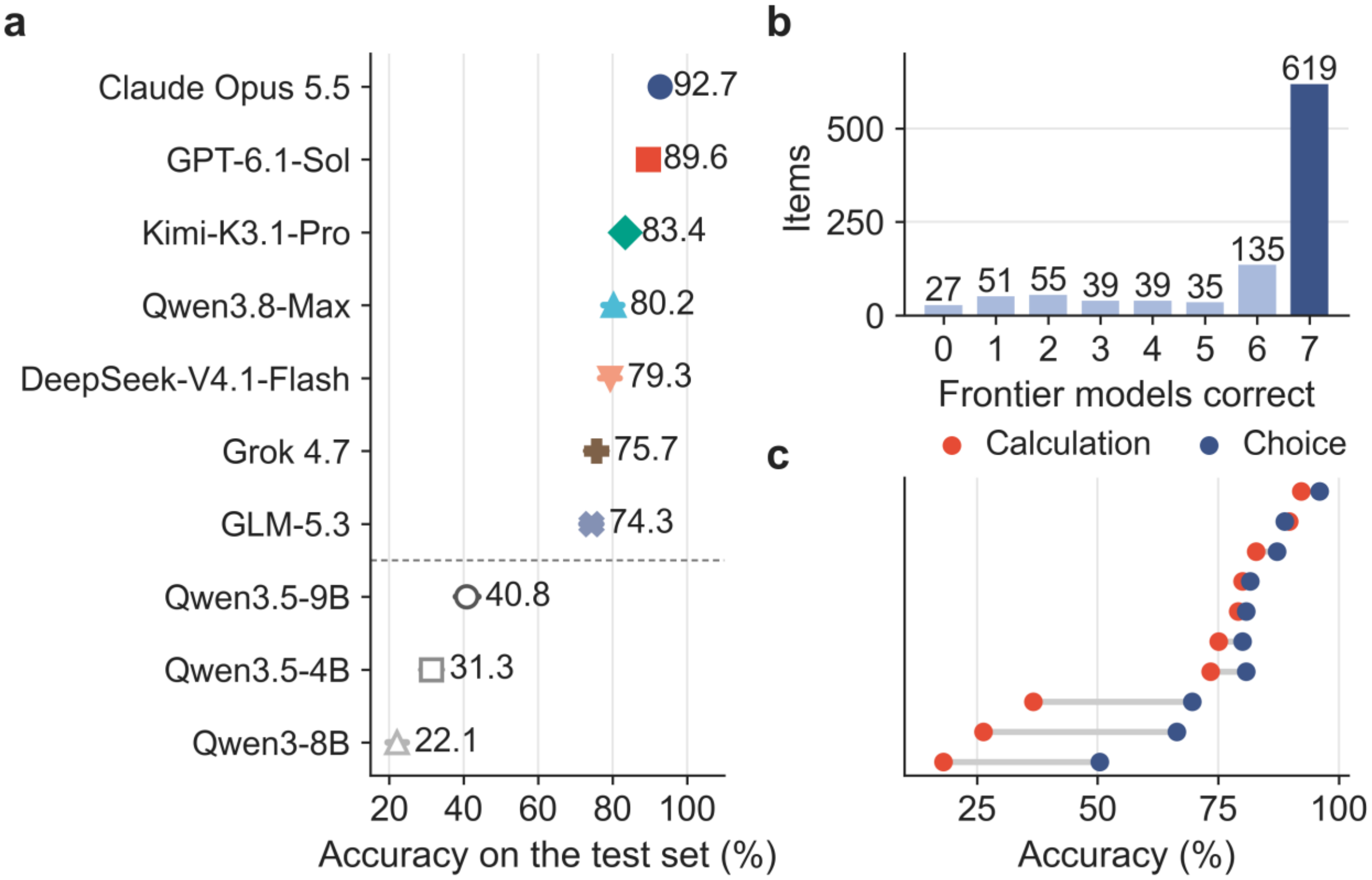

**Fig. 4.** Test performance by model. a, Overall accuracy with 95% CIs estimated from 2,000 bootstrap resamples. Frontier models are shown above the dashed line, and open markers denote small open-source models. b, Distribution of items by the number of frontier models answering correctly. c, Calculation versus choice accuracy, ordered as in a.

**Table 2.**
Test accuracy by model

| Model | Overall accuracy (%) | 95% CI (%) | Calculation (%) | Choice (%) |
| --- | --- | --- | --- | --- |
| Frontier models | | | | |
| Claude Opus 5.5 | 92.7 | 91.1–94.2 | 92.2 | 96.0 |
| GPT-6.1-Sol | 89.6 | 87.6–91.5 | 89.7 | 88.8 |
| Kimi-K3.1-Pro | 83.4 | 81.1–85.7 | 82.9 | 87.2 |
| Qwen3.8-Max | 80.2 | 77.6–82.6 | 80.0 | 81.6 |
| DeepSeek-V4.1-Flash | 79.3 | 76.7–81.9 | 79.1 | 80.8 |
| Grok 4.7 | 75.7 | 72.9–78.3 | 75.1 | 80.0 |
| GLM-5.3 | 74.3 | 71.6–77.0 | 73.4 | 80.8 |
| Small open-source models | | | | |
| Qwen3.5-9B | 40.8 | 37.9–43.9 | 36.7 | 69.6 |
| Qwen3.5-4B | 31.3 | 28.7–34.1 | 26.3 | 66.4 |
| Qwen3-8B | 22.1 | 19.6–24.7 | 18.1 | 50.4 |

Note. The benchmark contains 875 calculation items and 125 choice items (93 multiple-response and 32 single-response items). The 95% CIs were computed from 2,000 item-level bootstrap resamples.

**Table 3.**
Paired tests for adjacent models

| Model A | Model B | Only A correct | Only B correct | p |
|---|---|---|---|---|
| Claude Opus 5.5 | GPT-6.1-Sol | 68 | 37 | 0.00322 |
| GPT-6.1-Sol | Kimi-K3.1-Pro | 91 | 29 | $1.22×10^{-8}$ |
| Kimi-K3.1-Pro | Qwen3.8-Max | 63 | 31 | 0.00126 |
| Qwen3.8-Max | DeepSeek-V4.1-Flash | 53 | 44 | 0.417 |
| DeepSeek-V4.1-Flash | Grok 4.7 | 76 | 40 | 0.00107 |
| Grok 4.7 | GLM-5.3 | 78 | 64 | 0.275 |
| GLM-5.3 | Qwen3.5-9B | 363 | 28 | $1.99×10^{-75}$ |
| Qwen3.5-9B | Qwen3.5-4B | 133 | 38 | $1.48×10^{-13}$ |
| Qwen3.5-4B | Qwen3-8B | 139 | 47 | $9.40×10^{-12}$ |

Note. Models are ordered by overall accuracy. Two-sided p values were obtained from exact McNemar tests on discordant items.

Although the top-performing model approached 93% accuracy, only 619 of the 1,000 items (61.9%) were solved by all 7 frontier models, whereas 27 items were missed by all 7 models and 51 items were solved by only a single frontier model (Fig. 4b). Of those 51 uniquely solved items, 30 were answered correctly by Claude Opus 5.5 and 15 by GPT-6.1-Sol. Across the benchmark, 354 items produced mixed outcomes among the frontier models, providing substantial discriminative resolution.

Disparities between item formats were pronounced among the small open-source models, which achieved 50.4%–69.6% accuracy on choice items compared with 18.1%–36.7% on calculation items—a within-model deficit of 32.3–40.1 percentage points (Fig. 4c). By contrast, the format gap did not exceed 7.4 percentage points for any frontier model. Benchmarks restricted to multiple-choice questions would therefore substantially overestimate the readiness of small models for quantitative wind engineering tasks.

Performance also varied substantially across wind energy subdomains (Fig. 5). Among the 7 frontier models, mean accuracy was highest in O&M diagnostics (91.6%) and lowest in grid integration and power quality (77.6%), where the small open-source models scored only 8.0%–14.0%. Mean frontier-model accuracy also fell below 80.0% in blade aerodynamics, pitch and yaw control, and towers and foundations. Notably, O&M diagnostics had the lowest median condition count among calculation items, whereas blade aerodynamics had the highest, indicating that parameter count contributes alongside domain specificity to subdomain difficulty, as examined directly in Section 2.3.

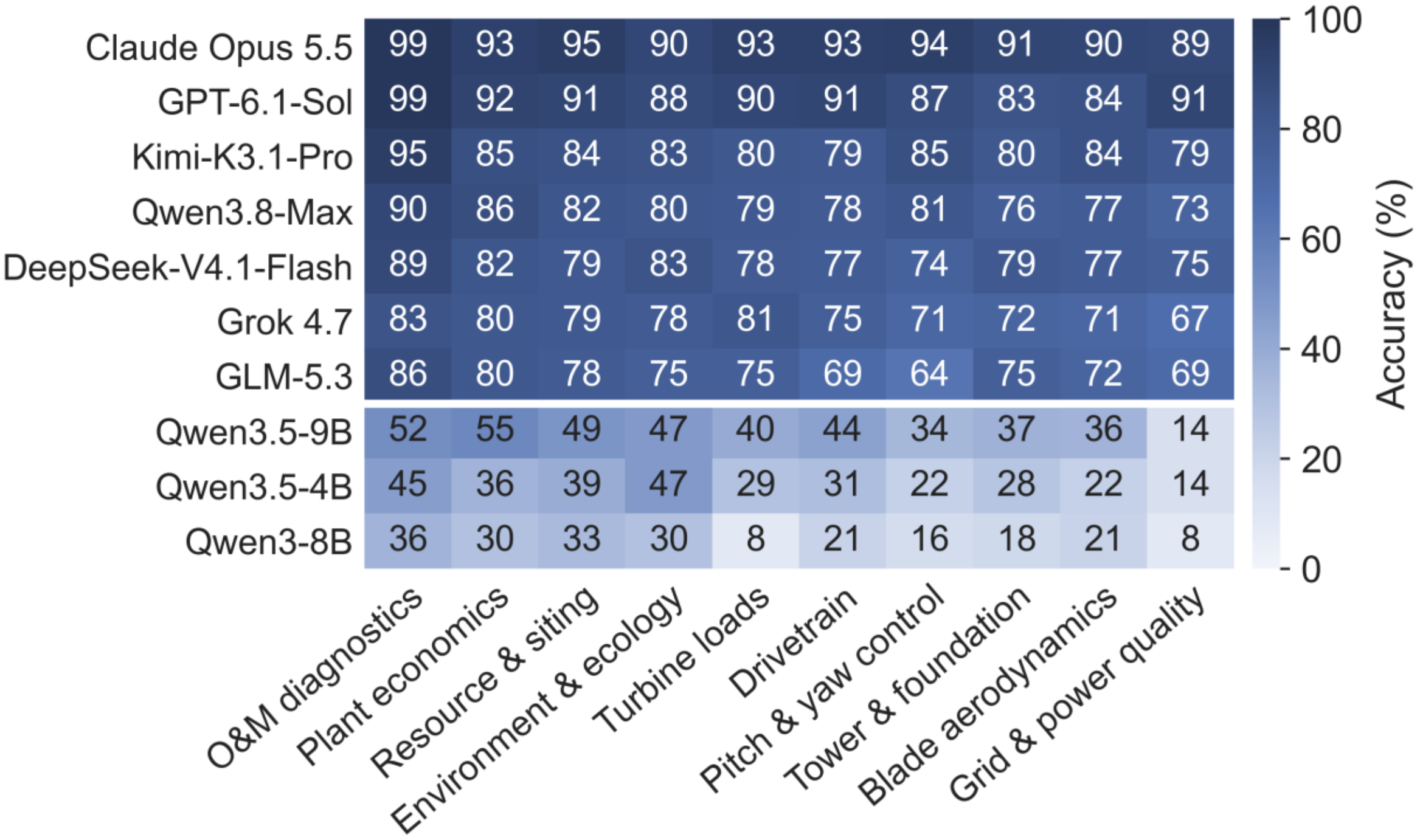

**Fig. 5.** Model accuracy (%) in the 10 subdomains, ordered by decreasing mean accuracy of the seven frontier models. Frontier models appear above the white line.

### *2.3 Condition-rich items and shared errors*

Under the assumption of independent errors, the expected joint error count for any pair of models equals the test-set size multiplied by the product of their marginal error rates. Observed joint error counts across pairs of frontier models were 2.84–4.74 times the independence expectation (Fig. 6a), and a large fraction of the items missed by Claude Opus 5.5 were also missed by other frontier models. Error overlap was highest among models of comparable overall accuracy: across pairs formed by Kimi-K3.1-Pro, Qwen3.8-Max and DeepSeek-V4.1-Flash, intersecting errors accounted for 58.7%–61.4% of the union of their incorrect items.

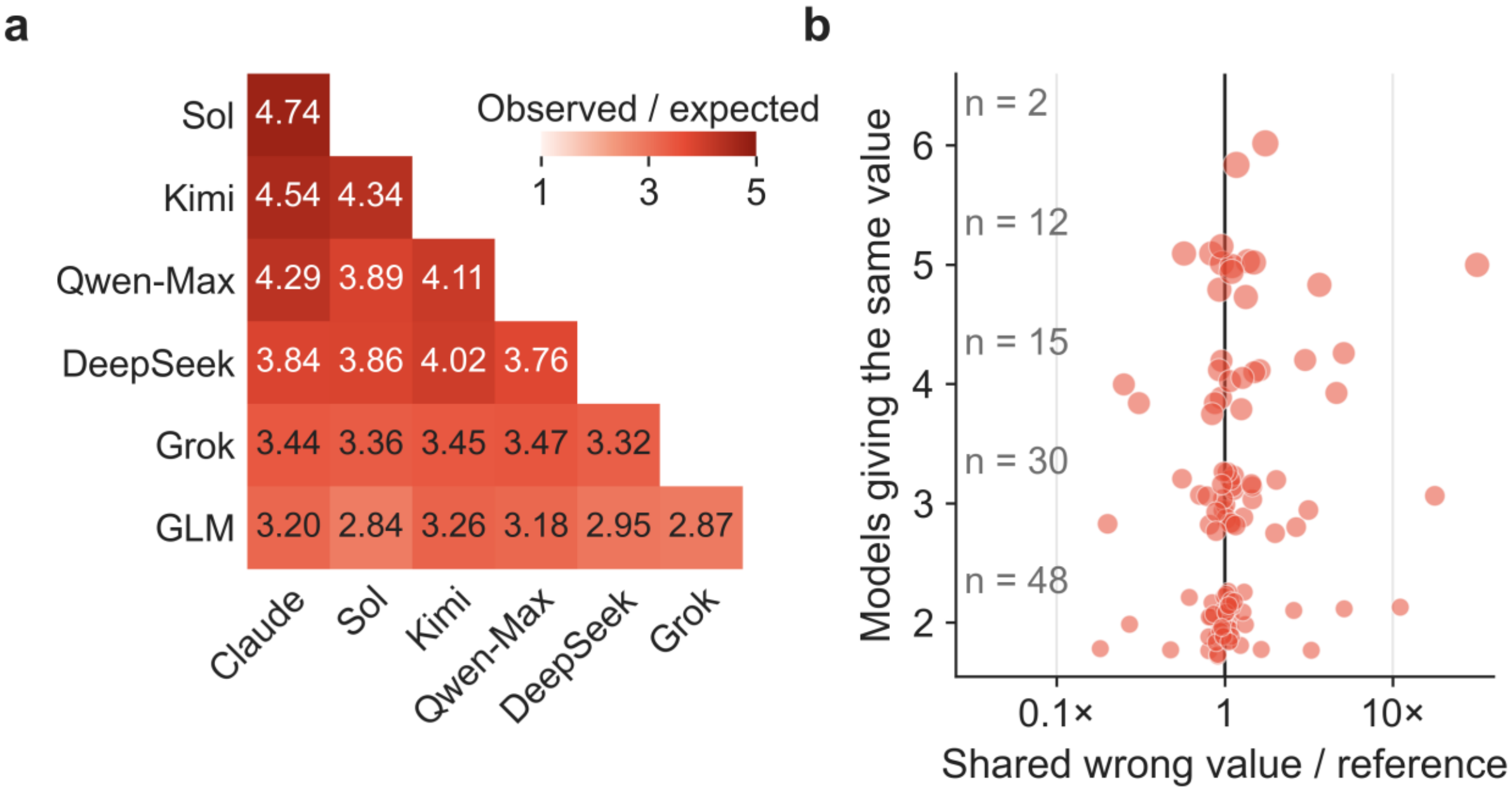

**Fig. 6.** Error overlap among frontier models. a, Ratio of observed to expected joint error counts under error independence. Shortened model labels in Figs. 6–11 denote Claude Opus 5.5 (Claude), GPT-6.1-Sol (Sol), Kimi-K3.1-Pro (Kimi), Qwen3.8-Max (Qwen-Max), DeepSeek-V4.1-Flash (DeepSeek), Grok 4.7 (Grok) and GLM-5.3 (GLM). b, Calculation items on which two or more frontier models returned an identical wrong numerical value (within 1% relative difference). The horizontal axis shows the ratio of the shared wrong value to the reference value on a logarithmic scale, and n denotes the item count at each agreement level.

Among the 6 frontier models for which full response text was available, at least 2 models produced incorrect numerical answers on 211 calculation items. On 113 of these items, identical wrong numerical values (within a 1% relative difference) were returned by at least 2 models, with agreement among at least 3 models on 62 items and at least 4 models on 31 items (Fig. 6b). On item WB-7707, which requires bilinear interpolation across wind-field grid corners under OpenFAST rules, all 6 models returned 376.32 N instead of the reference value of 216.38 N—matching the exact value obtained when corner wind speed is substituted directly without spatial interpolation. Shared numerical errors were observed across all 10 subdomains, occurring most frequently in grid integration and power quality, pitch and yaw control, and wind resource assessment and siting (14 items each) and least frequently in O&M diagnostics (4 items).

Across 1,027 incorrect calculation responses collected from the 6 frontier models, 30.2% lay within 10% of the reference value and 39.8% differed by between 10% and a factor of 2, together accounting for 70.0% of all calculation errors (Fig. 7). An additional 18.1% deviated by more than a factor of 2 (13.6% within factors of 2–10 and 4.48% beyond a factor of 10), 6.72% exhibited sign reversals or zero values, and 5.16% omitted a numerical answer. Most erroneous outputs therefore remained within the right order of magnitude, consistent with appropriate governing equations being selected while an individual condition or intermediate step was misapplied; nevertheless, deviations exceeding the 1% engineering tolerance remain unacceptable for quantitative design verification.

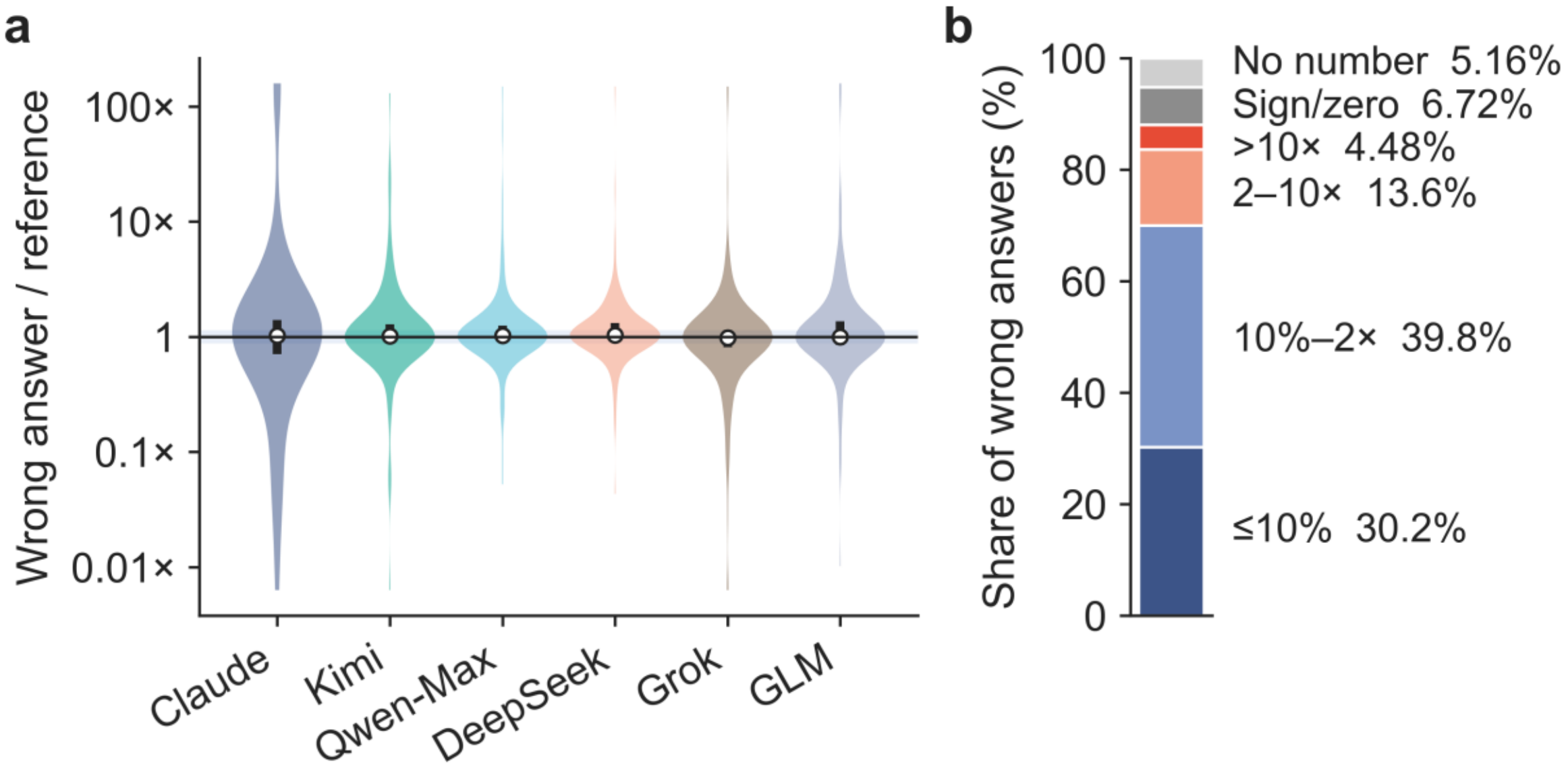

**Fig. 7.** Deviations of incorrect calculation answers from reference values. a, Ratios of incorrect answers to reference values by frontier model on a logarithmic scale; violins show density distributions, black bars span IQRs, white circles mark medians and horizontal shading indicates ±10%. b, Breakdown of 1,027 incorrect answers across six deviation categories.

To evaluate whether higher parameter counts increase error rates, calculation items were partitioned into quintiles by condition count. Accuracy declined across higher condition-count quintiles for all 10 models (Fig. 8a): between the lowest quintile (median 6 conditions) and the highest quintile (median 25.5 conditions), accuracy dropped from 95.9% to 89.2% for Claude Opus 5.5, from 84.8% to 59.7% for Grok 4.7, and from 52.0% to 11.8% for Qwen3.5-9B. This association was quantified via logistic regression on log-transformed condition count with subdomain fixed effects (Eq. 1).

$$\operatorname{logit} P(y_i = 1) = \beta_0 + \beta \log_2 c_i + \gamma_{d(i)} \tag{1}$$

Here, $y_i$ indicates whether item $i$ was answered correctly, $c_i$ denotes its condition count, and $\gamma_{d(i)}$ represents the fixed effect for its subdomain. The odds ratio (OR) of a correct response per doubling of condition count is given by $e^{\beta}$. The pooled OR across the 7 frontier models was 0.698, and individual ORs remained below unity for every model, ranging from 0.588 to 0.838 among frontier models (0.718 for Claude Opus 5.5) and from 0.450 to 0.605 among small open-source models (Fig. 8b). Because subdomain fixed effects were controlled, this decline is not explained by between-subdomain topic differences; rather, it reflects a consistent degradation as more engineering parameters must be tracked simultaneously, paralleling complexity-induced accuracy drops reported on synthetic mathematical word problems [33].

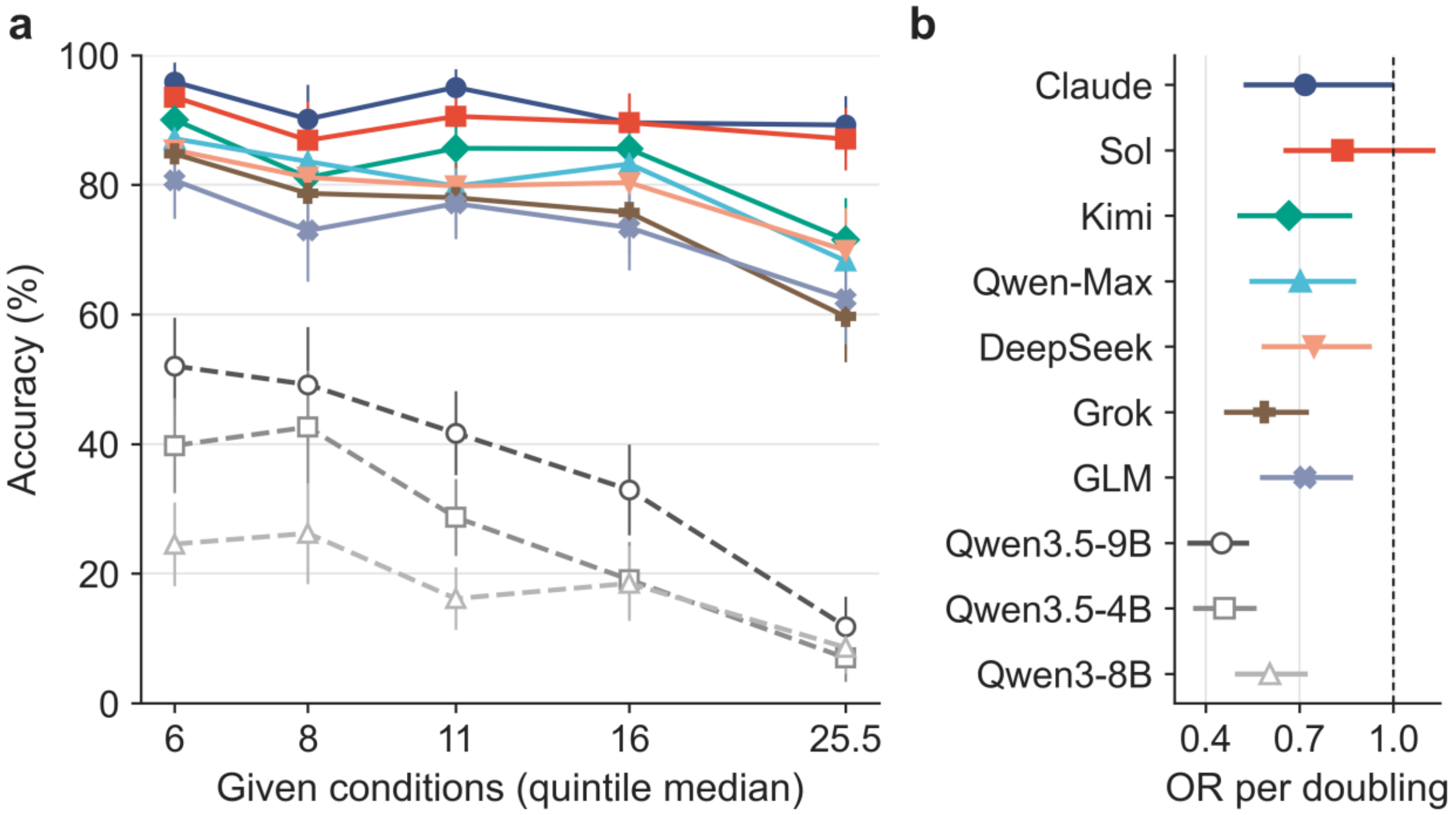

**Fig. 8.** Calculation accuracy as a function of condition count. a, Model accuracy across condition-count quintiles plotted against quintile median count on a logarithmic axis; error bars indicate 95% CIs, and open markers with dashed lines denote small open-source models. b, Estimated ORs for a correct response per doubling of condition count, adjusted for subdomain fixed effects, with 95% bootstrap CIs.

### *2.4 Reasoning length and incorrect answers*

The relationship between calculation errors and output length was next examined across models generating extended derivations. Reasoning length is defined as the number of output tokens—the subword units produced during generation—measured from provider-reported output token counts for API models and from initial local responses for small open-source models. Across frontier models with reported token counts, longer reasoning outputs were not associated with higher aggregate accuracy (Table 4 and Fig. 9). Median reasoning length was 1,360 tokens for Claude Opus 5.5, 20,600 tokens for Kimi-K3.1-Pro, and 33,600–41,600 tokens across the other 4 frontier models—a 30.7-fold span. Claude Opus 5.5 combined the shortest outputs with the highest accuracy, whereas Qwen3.8-Max and GLM-5.3 differed by less than 3.0% in mean reasoning length yet by 5.9 percentage points in accuracy, indicating that differences in accuracy across models are governed by reasoning efficiency rather than raw token volume.

**Table 4.**
Reasoning length by model

| Model | Median (tokens) | Mean (tokens) | 90th percentile (tokens) | Wrong-to-correct ratio (difficulty stratified) |
| --- | --- | --- | --- | --- |
| Frontier models | | | | |
| Claude Opus 5.5 | 1,360 | 3,200 | 8,080 | — |
| Kimi-K3.1-Pro | 20,600 | 30,200 | 71,400 | 1.63 |
| Qwen3.8-Max | 41,100 | 45,200 | 91,000 | 1.73 |
| DeepSeek-V4.1-Flash | 33,700 | 44,700 | 110,000 | 1.77 |
| Grok 4.7 | 41,600 | 48,900 | 98,100 | 1.94 |
| GLM-5.3 | 33,600 | 43,900 | 104,000 | 1.11 |
| Small open-source models | | | | |
| Qwen3.5-9B | 29,600 | 25,500 | 32,800 | — |
| Qwen3.5-4B | 23,700 | 23,500 | 32,800 | — |
| Qwen3-8B | 16,100 | 16,000 | 26,500 | — |

Note. Reasoning token counts were not reported by the GPT-6.1-Sol API provider. Difficulty strata were defined by the number of other frontier models answering each item correctly, and weighted wrong-to-correct ratios were computed across strata containing at least 5 correct and 5 incorrect responses. No ratio is reported for Claude Opus 5.5 because only 73 items were answered incorrectly, leaving insufficient discordant counts across strata, and token statistics for small open-source models reflect initial local runs under a 32,768-token generation cap.

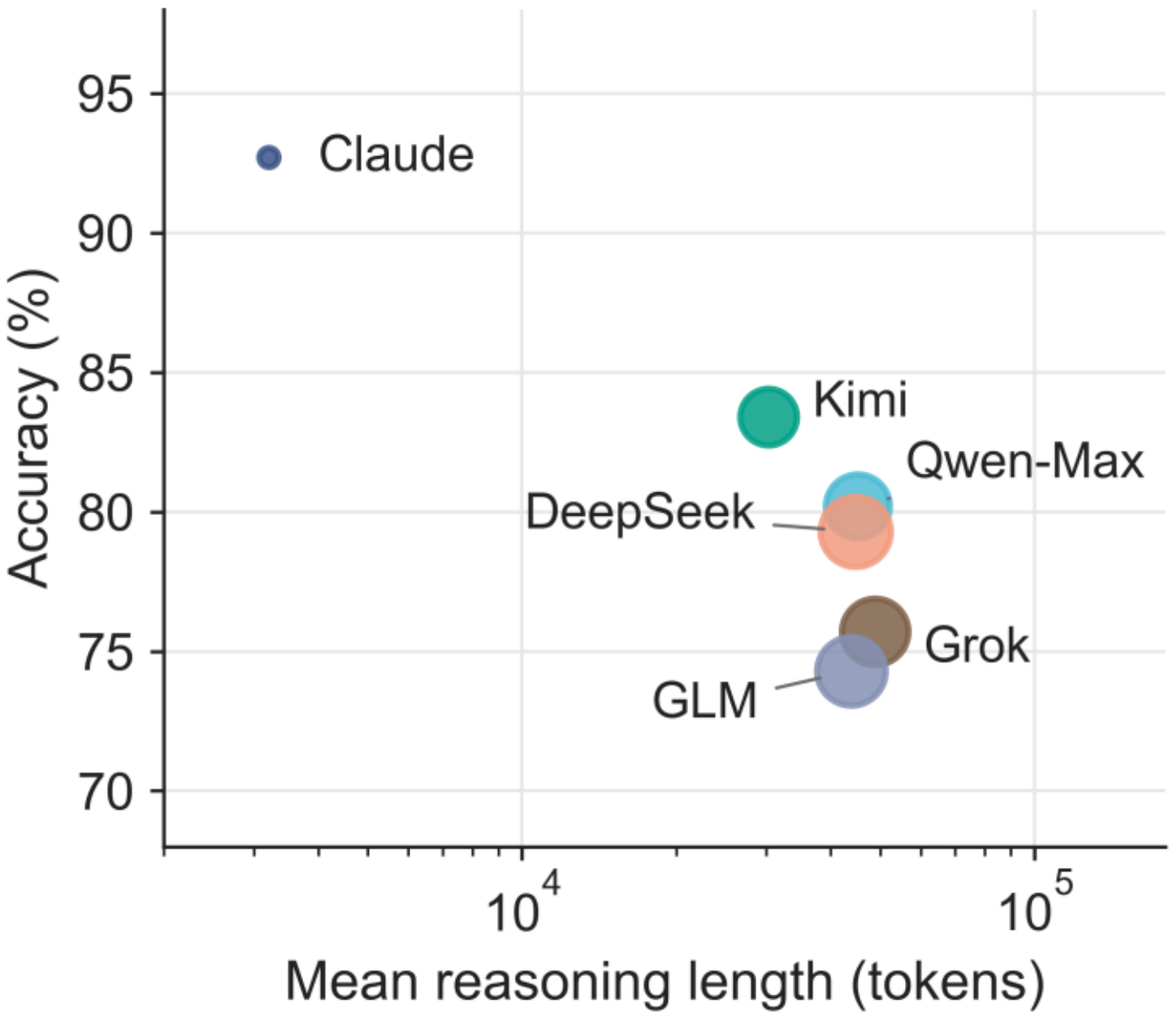

**Fig. 9.** Accuracy and mean reasoning length of frontier models. The horizontal axis is logarithmic. Bubble area is proportional to the 90th percentile of each model's reasoning length. GPT-6.1-Sol is omitted because its provider did not report token counts.

Within each long-reasoning frontier model, incorrect responses were substantially longer than correct responses, with unadjusted median wrong-to-correct length ratios of 1.39–2.01 across Kimi-K3.1-Pro, Qwen3.8-Max, DeepSeek-V4.1-Flash, Grok 4.7 and GLM-5.3. Because harder items naturally demand longer derivations, items were stratified by a difficulty proxy defined as the number of other frontier models answering the item correctly, and within-stratum median wrong-to-correct length ratios were aggregated with item-count weights. After difficulty stratification, incorrect responses remained 1.11–1.94 times as long as correct responses (Fig. 10), indicating that extended traces within a given difficulty level frequently reflect unresolved calculation loops or repeated self-correction attempts.

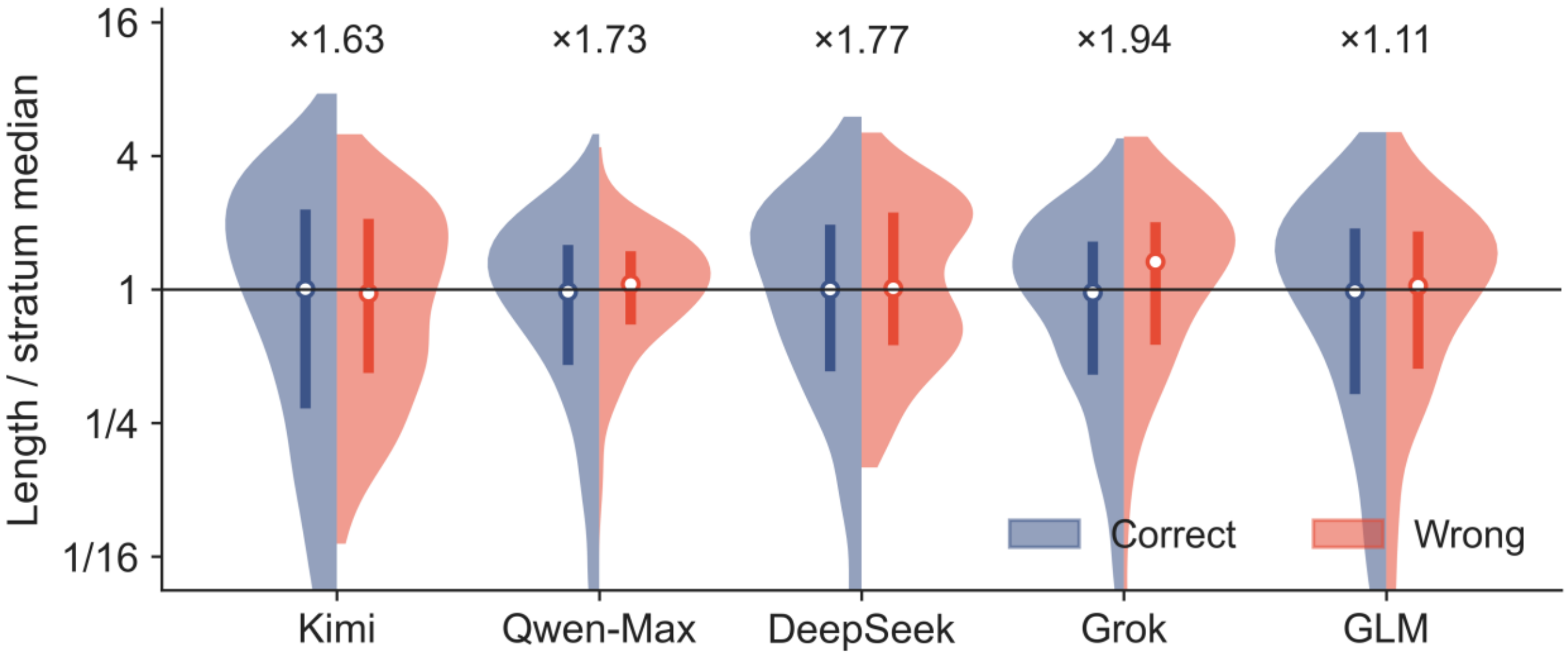

**Fig. 10.** Reasoning length for correct and incorrect answers after difficulty stratification. Items are stratified by the number of other frontier models answering correctly. The vertical axis shows length relative to its stratum median on a log scale. Left and right halves show correct and incorrect answers, respectively. Bars mark interquartile ranges and white dots mark medians. Labels above each model show the weighted wrong-to-correct length ratio.

When responses were binned by reasoning length, accuracy declined markedly at extreme trace lengths (Fig. 11). For outputs within 16,000 tokens, accuracies of the 5 long-reasoning frontier models ranged from 81.8% to 100%, whereas above 64,000 tokens—a regime accounting for 12.2%–32.6% of responses from these models—accuracy dropped to 57.0%–68.0%. Specifically, accuracy declined from 87.7% in the 4,000–8,000-token bin to 57.0% above 64,000 tokens for GLM-5.3, and from 97.5% in the 8,000–16,000-token bin to 63.2% above 64,000 tokens for Qwen3.8-Max, consistent with inverse test-time scaling patterns reported in general reasoning tasks [24,25].

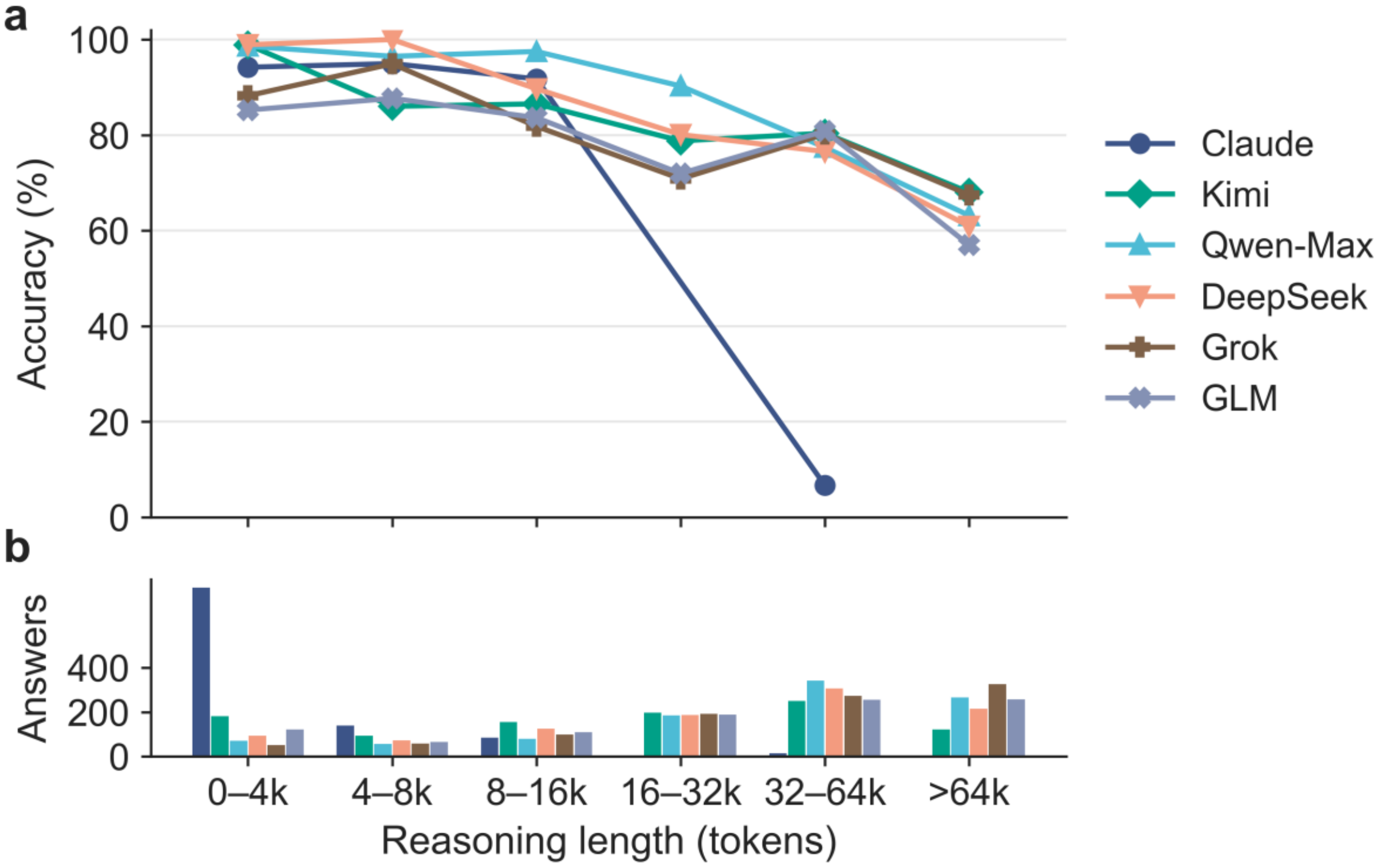

**Fig. 11.** Accuracy by reasoning length. a, Frontier model accuracy by length bin, restricted to bins with at least 10 responses. b, Response counts by bin.

Because internal attention weights and raw reasoning tokens were not exposed by the commercial frontier APIs, token-level condition tracking was conducted on Qwen3-8B, which exhibits the same downward accuracy trend with condition count (Fig. 8) and provides full open-weight access across all transformer layers.

Two Qwen3-8B traces of comparable length (~14,300 tokens) illustrate contrasting temporal patterns of condition mentions (Fig. 12). In the correct trace (WB-6535), all 7 given conditions were cited within the first 30% of the trace, accounting for 71.7% of all condition mentions before uninterrupted numerical evaluation proceeded. In the incorrect trace (WB-8650), only 6.5% of condition mentions occurred in the first 30% of the trace, whereas 39.3% occurred in the final 30% as condition values were repeatedly rewritten. Meanwhile, attention directed to the original prompt conditions decayed along a nearly identical trajectory in both traces, falling to 10.5%–11.4% of its initial level near completion (Fig. 12c). Late numerical mentions therefore persisted even after direct attention to the prompt conditions had largely faded, motivating quantitative analysis of attention allocation at repetition events in Section 2.5.

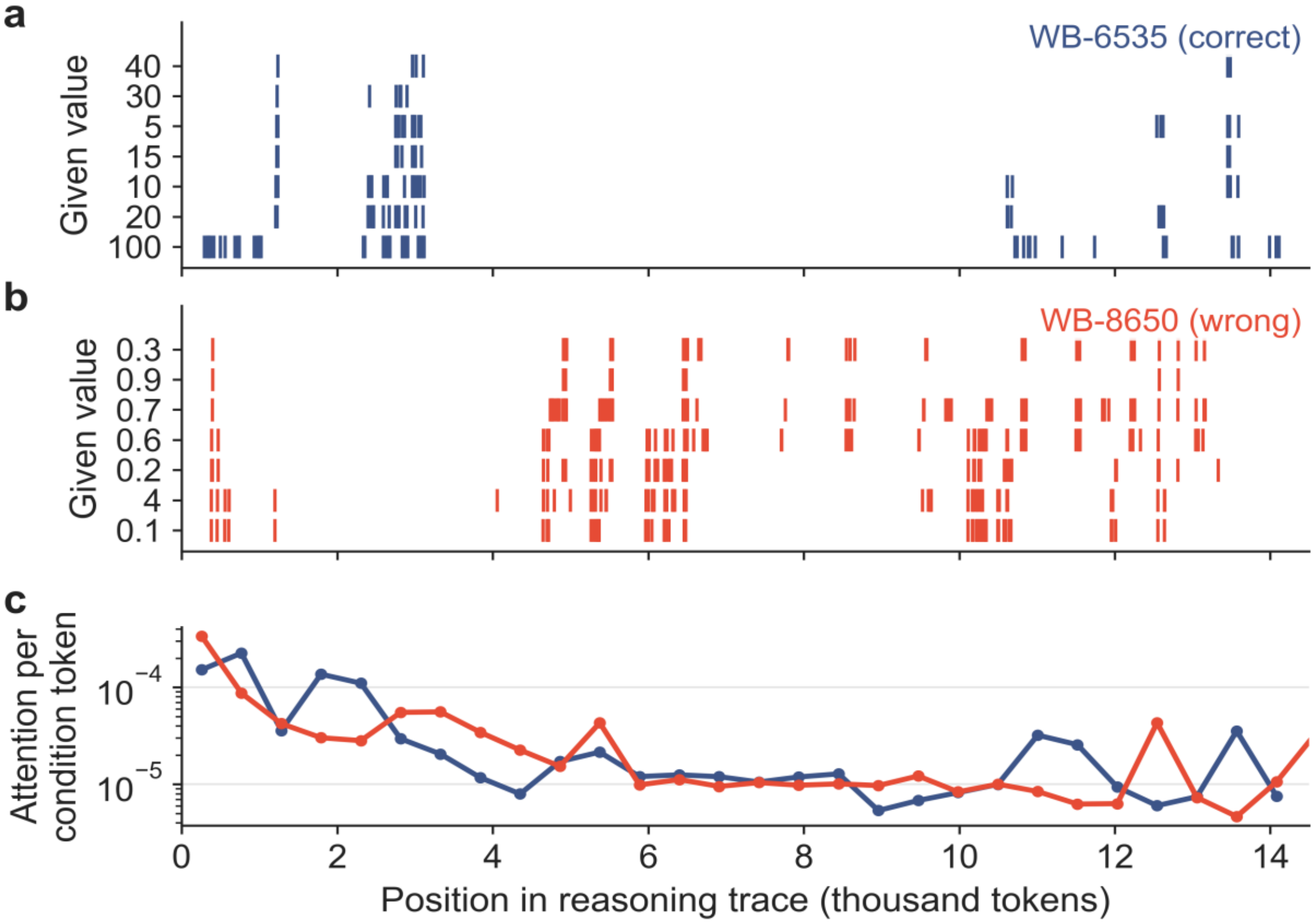

**Fig. 12.** Two Qwen3-8B traces of similar length. a, A correct trace (WB-6535, 14,280 tokens). Each row denotes one given condition, with ticks where its numerical value is written. b, An incorrect trace (WB-8650, 14,350 tokens). c, Attention per condition token in the two traces on a log scale, with blue for a and red for b.

A consistent temporal divergence was observed across 836 normally terminated Qwen3-8B calculation traces containing at least 3 given conditions, partitioned into 3 length regimes (Fig. 13). Here, verbatim repetitions of prompt condition literals within a reasoning trace—labelled re-quotes in Figs. 1e, 13 and 15b—were tallied across trace deciles. While decile distributions were nearly indistinguishable for traces shorter than 12,000 tokens, correct responses concentrated a higher share of condition re-quotes in early deciles within both the 12,000–20,000-token and above-20,000-token groups. For traces exceeding 20,000 tokens, 32.3% of condition re-quotes in correct traces occurred within the first 30% of the trace and 24.0% in the final 30%, compared with 27.0% and 30.2%, respectively, in incorrect traces.

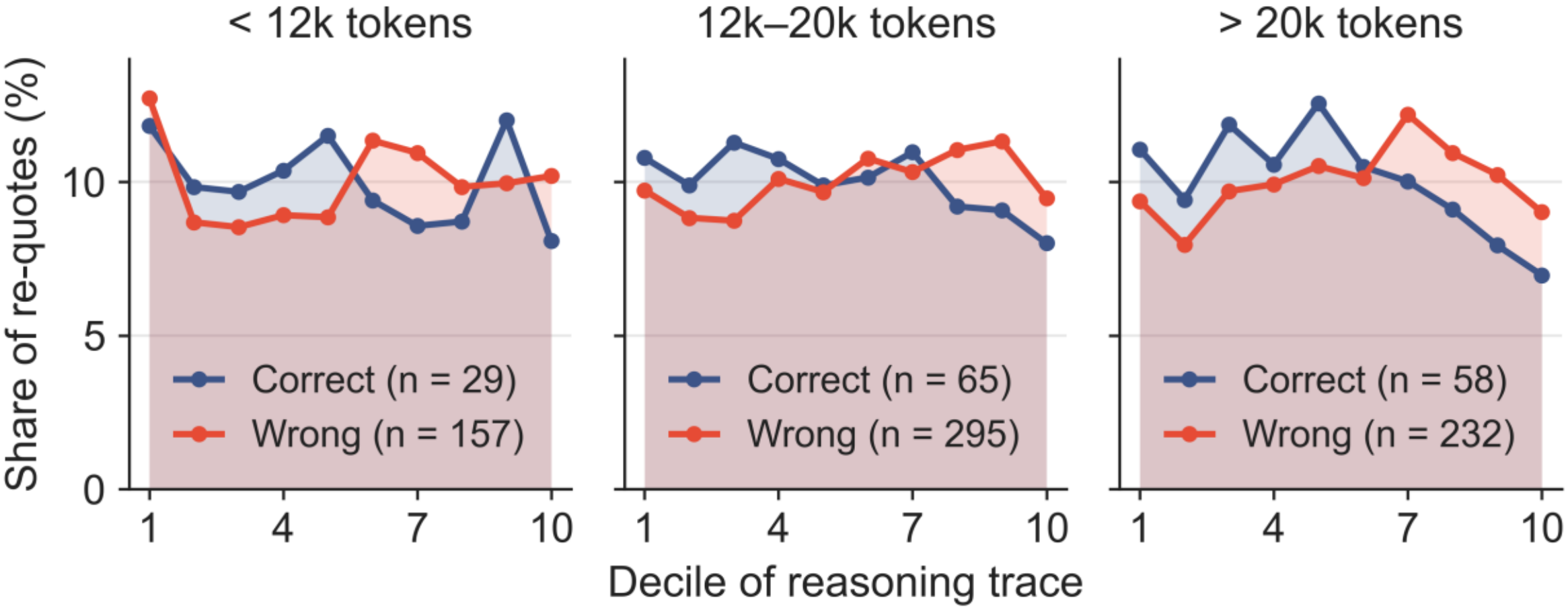

**Fig. 13.** Temporal distribution of verbatim condition repetitions (re-quotes) across reasoning-trace deciles, stratified into three trace-length groups (< 12,000 tokens, 12,000–20,000 tokens and > 20,000 tokens). The vertical axis gives the percentage of condition re-quotes falling in each decile, and n denotes the trace count.

## *2.5 Condition dilution: attention analysis and an upper bound*

To measure attention to prompt conditions directly, 124 length-matched pairs of correct and incorrect Qwen3-8B calculation traces (248 traces in total; within-pair length difference ≤ 10%; median length 16,600 tokens) were replayed. Each original prompt concatenated with its generated reasoning tokens was passed through the model in a single deterministic forward pass without text regeneration, recording token-level attention weights across every layer and attention head. Prompt tokens overlapping numerical condition literals are termed condition tokens, and layer-wise condition attention is defined in Eq. (2).

$$C_l(t) = \frac{1}{H} \sum_{h=1}^{H} \sum_{j \in G} a_{t,j}^{(l,h)} \tag{2}$$

Here $a_{t,j}^{(l,h)}$ denotes the attention weight in layer $l$ and head $h$ that position $t$ assigns to position $j$. $H$ is the number of heads, and $G$ is the set of condition tokens. $C_l(t)$ is the sum of attention assigned by position $t$ to all condition tokens. Dividing by the number of condition tokens $G$ gives attention per condition token.

A monotonic downward trend in attention per condition token was observed across all 248 replayed traces (Fig. 14). In the final 1,000 tokens, attention per condition token fell to a median of 8.55% of its level in the first 1,000 tokens, dropping below 50% in 98.8% of traces. Log–log regression slopes were negative in every trace, with a median slope of −0.908 (IQR: −1.000 to −0.792), closely approximating inverse decay with trace position. By contrast, attention directed to the initial sequence token declined only modestly from a median of 0.353 in the first 1,000 tokens to 0.227 in the final 1,000 tokens, consistent with the attention-sink phenomenon [34], whereas attention to the remaining non-condition prompt text fell to 12.7% of its initial value. Context growth thus selectively eroded attention to substantive problem text, including the numerical conditions.

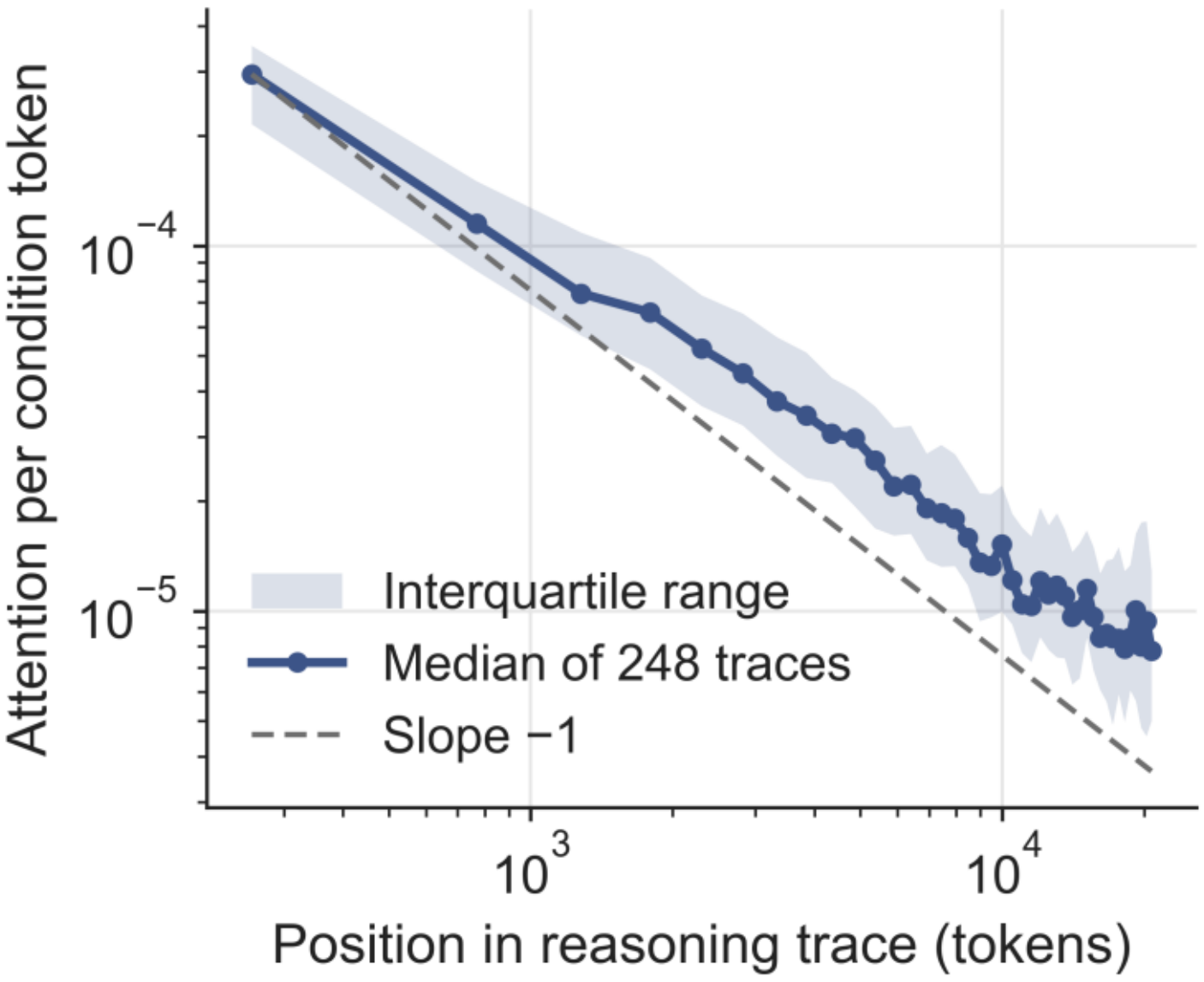

**Fig. 14.** Attention per condition token by position in the reasoning trace. The line shows the median across 248 traces, with shading for the interquartile range. The dashed line has reference slope −1. Both axes are logarithmic. Attention is averaged over layers and heads.

Across transformer depth, condition attention was concentrated in layers 19–30 and peaked at layer 25, weakening uniformly at later trace positions (Fig. 15a). Attention routing when a given numerical condition was rewritten (re-quoted) in the trace was further quantified across 12,616 repetition events identified in 60 traces. Mean aggregate attention directed to earlier trace copies of the value was 18.4 times that directed to the original prompt value, exceeding prompt-value attention in 97.6% of events and rising from a ratio of 10.5 within the first 2,000 tokens to 31.2 between 8,000 and 16,000 tokens (Fig. 15b). As reasoning progresses, numerical retrieval therefore shifts predominantly from the authoritative prompt specification to model-generated copies; if an intermediate value is misread or miscalculated, subsequent steps attend primarily to that flawed copy rather than re-verifying the prompt, producing order-of-magnitude-preserving deviations of the type documented in Section 2.3.

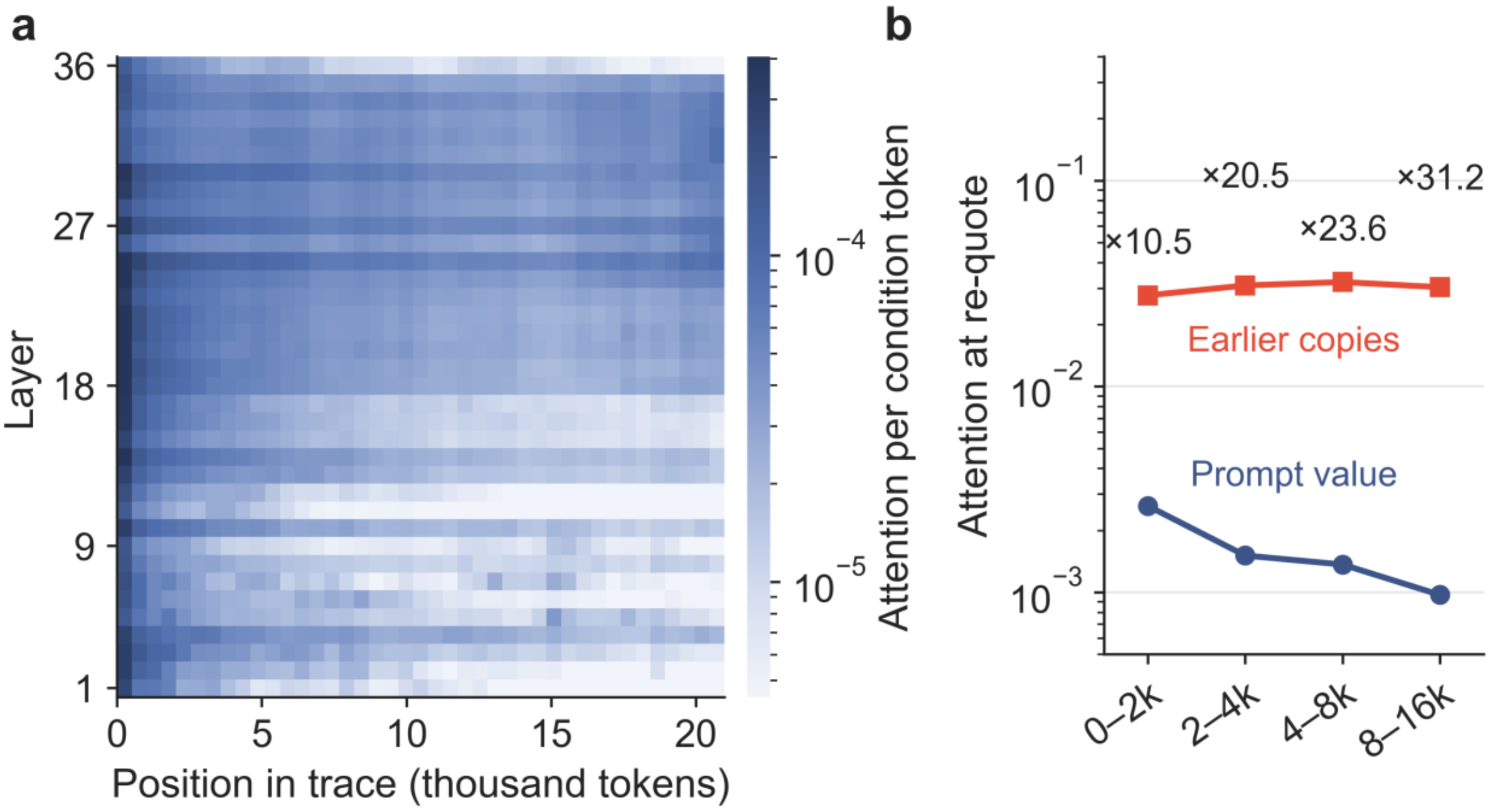

**Fig. 15.** Layer-wise condition attention and attention routing at value repetitions (re-quotes). a, Attention per condition token across layers and trace positions (in thousand tokens) on a logarithmic colour scale. b, Aggregate attention assigned to the original prompt value versus earlier trace copies at repetition (re-quote) events across trace-position bins (0–2,000 to 8,000–16,000 tokens); labels indicate the ratio of prior-copy attention to prompt-value attention.

Condition attention also scaled sublinearly with the number of prompt condition tokens (Fig. 16). Over the first 2,000 reasoning tokens, total condition attention increased with prompt condition-token count with a log–log slope of 0.691, corresponding to a decrease in mean attention per condition token with a log–log slope of −0.309 ($r = -0.582, p < 10^{-23}$). Each individual parameter therefore receives a smaller share of initial attention in parameter-rich prompts, reinforcing the accuracy degradation observed at higher condition counts in Section 2.3.

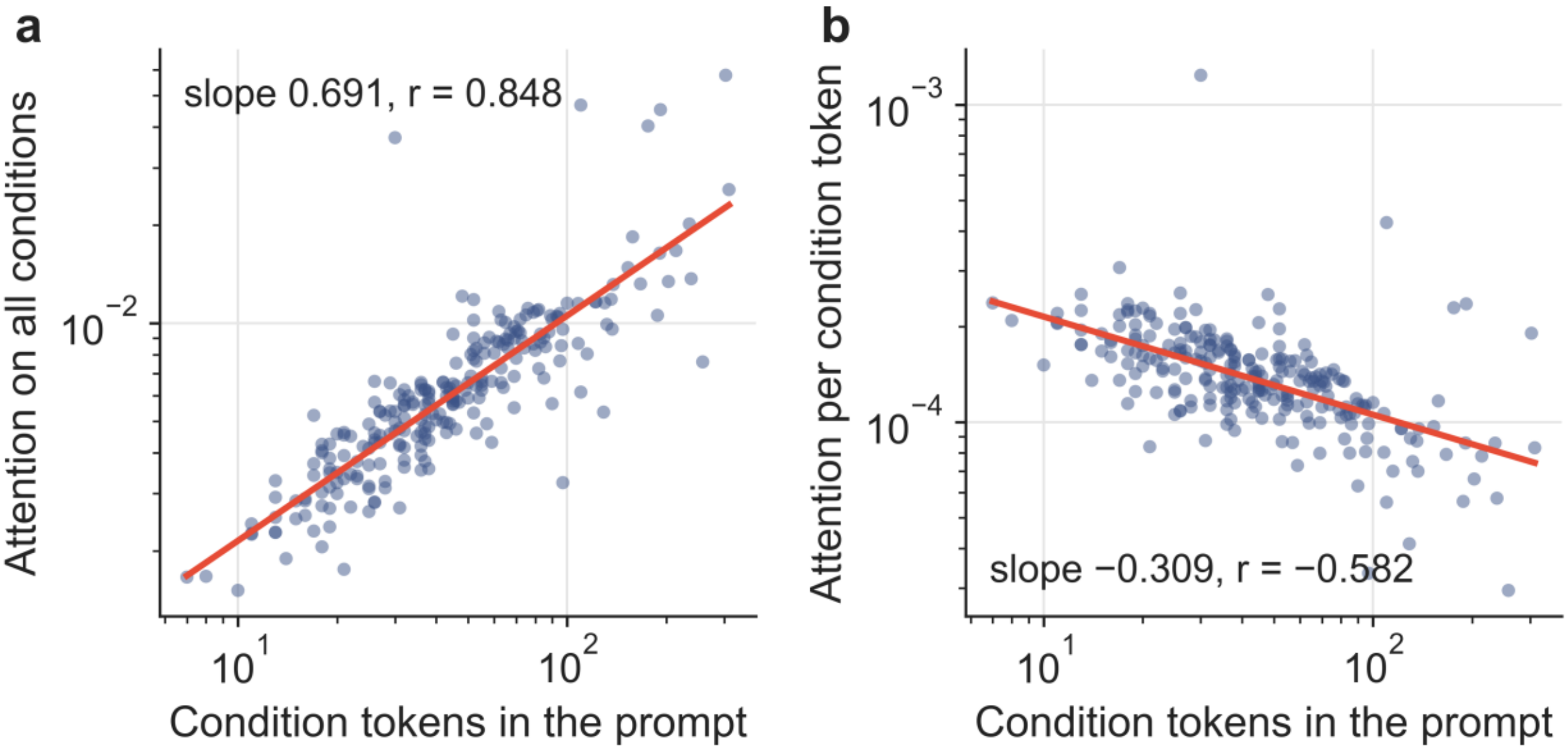

**Fig. 16.** Attention allocation by condition-token count. a, Total attention to condition tokens in the first 2,000 trace tokens. b, Attention per condition token. The horizontal axis shows the number of condition tokens in the prompt. Both axes are logarithmic, and the red line is the regression fit.

The functional form of causal softmax normalisation accounts for this inverse decay. In scaled dot-product attention [35], the attention weight assigned by query position $t$ to key position $j$ within a single head is

$$a_{t,j} = \frac{\exp(s_{t,j})}{\sum_{k \le t} \exp(s_{t,k})} \tag{3}$$

Here, $s_{t,j}$ is the query–key dot-product score. The denominator includes all tokens up to and including position $t$. The prompt length $n$ remains fixed, whereas the trace length $t - n$ increases during reasoning. Splitting the denominator into condition tokens, other prompt tokens and trace tokens gives the following expression for condition attention:

$$C(t) = \frac{S_G}{S_G + S_P + S_R(t)} \tag{4}$$

Here $S_G$, $S_P$ and $S_R(t)$ are the sums over the three respective token groups of the terms $\exp(s_{t,k})$. If the scores for condition tokens are at most $s_{\max}$ and those for trace tokens are at least $s_{\min}$, then $S_G \le |G|e^{s_{\max}}$ and $S_R(t) \ge (t - n)e^{s_{\min}}$. Substituting into Eq. (4) and dropping the non-negative term $S_P$ gives

$$C(t) \le \frac{A}{A + t - n}, \qquad A = |G|e^{s_{\max} - s_{\min}} \tag{5}$$

When $t$ is much larger than $n$ and $A$, the upper bound in Eq. (5) scales asymptotically as $A/t$, yielding a log–log slope of −1. Under bounded query–key scores—consistent with theoretical expressivity bounds on fixed-precision softmax self-attention [36,37]—the maximum attention share available to a fixed set of prompt conditions contracts inversely with context length unless the score margin of condition tokens over trace tokens grows proportionally to $log\ t$. This structural consequence of causal softmax normalisation is termed condition dilution. Empirically, the median within-trace decay slope of −0.908 closely matched the asymptotic −1 bound (Fig. 17a), and fitting the single-parameter curve of Eq. (5) to median total condition attention yielded $A = 5.89$ with a log-scale coefficient of determination of 0.932 (Fig. 17b).

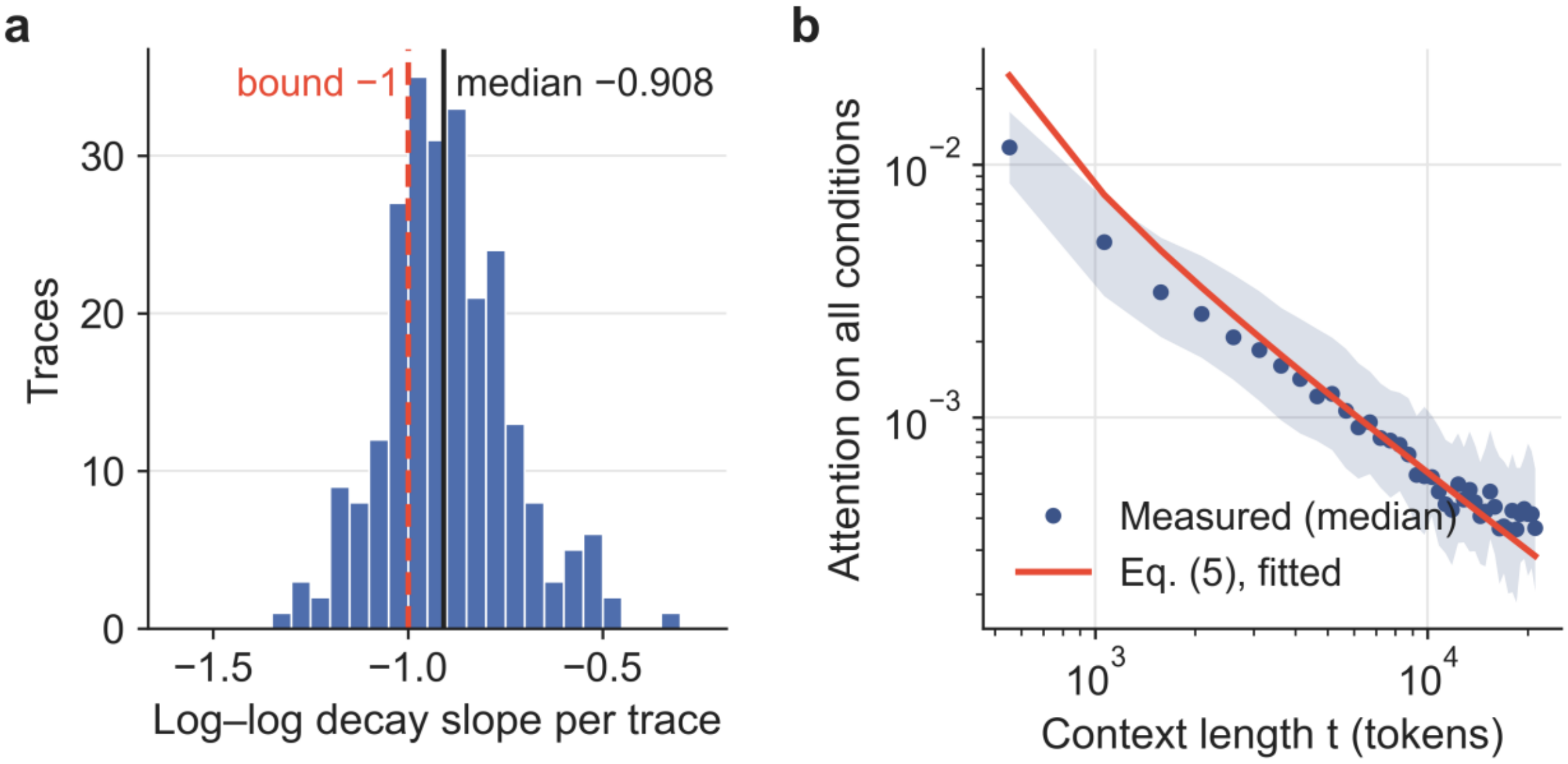

**Fig. 17.** Empirical condition attention and the softmax bound. a, Log–log decay slopes of 248 traces. The red dashed line denotes the asymptotic slope −1 of the bound, and the black line marks the median. b, Total attention to condition tokens versus context length. Points are medians, shading is the interquartile range, and the red curve is the fit of Eq. (5).

Equation (5) also constrains total attention to all condition tokens. Dividing that total by their number gives the mean attention per condition token:

$$\bar{c}(t) = \frac{C(t)}{|G|} \tag{6}$$

For a fixed total condition-attention budget, doubling the number of condition tokens would halve per-token attention; because empirical total attention grew sublinearly, per-token attention decayed with an exponent of −0.309 (Fig. 16b). Extended reasoning traces and large parameter sets thus jointly compress per-condition attention, consistent with the empirical accuracy trends in Sections 2.3 and 2.4. Equation (5) points to two complementary mitigation pathways: enlarging $A$ via architectural or training modifications that elevate prompt-condition logits relative to generated trace tokens, or limiting effective trace distance $t - n$ at deployment by curbing redundant reasoning steps and structured restatement or external variable binding of prompt parameters.

# 3 Discussion

## *3.1 Final-answer accuracy and the reliability of intermediate steps*

In WindBench, final numerical outputs are evaluated against a 1% relative tolerance on 874 of 875 calculation items, making an arithmetic or parameter-selection slip at any intermediate stage consequential. Even the strongest frontier model missed 7.3% of items, and unanimous correctness across all 7 frontier models was reached on only 61.9% of the benchmark. Whereas small open-source models exhibited a 32.3–40.1 percentage-point deficit between choice and calculation items—reflecting a gap between conceptual recognition and multi-step numerical execution—the corresponding gap among frontier models remained below 7.4 percentage points, with residual failures concentrated on condition-rich problems and extended traces. Because 70.0% of incorrect frontier-model values fell within a factor of 2 of the reference, coarse order-of-magnitude sanity checks are insufficient to screen out calculation errors.

The coexistence of high aggregate scores and systematic failure modes aligns with broader findings in scientific LLM evaluation. Instruction-tuned frontier models can still fail unpredictably on elementary items [38], and chemistry benchmarks likewise document foundational calculation weaknesses despite near-expert aggregate scores [32]. Because aggregate WindBench scores mask pronounced degradation on parameter-intensive problems, engineering evaluation reports should disaggregate calculation accuracy from choice accuracy and stratify performance by condition count, reporting top-quintile parameter-count accuracy separately when assessing models for engineering design verification.

### *3.2 Agreement between models and independent verification*

Cross-checking independent calculations is standard practice in engineering quality assurance, provided that verification sources fail independently. On WindBench, however, joint error rates across pairs of frontier models exceeded independence expectations by factors of 2.84–4.74, and identical wrong numerical values were produced by multiple models on 113 items—exemplified by item WB-7707, where all 6 analysed models omitted spatial grid interpolation and returned 376.32 N. Inter-model consensus can therefore arise from shared heuristic simplifications or correlated pretraining priors and cannot substitute for independent verification.

Correlated failures across distinct LLMs have likewise been triggered by numerical perturbations or irrelevant premises in mathematical word problems [39,40] and by rising compositional complexity [41]. In quantitative engineering workflows, multi-model voting is therefore vulnerable to shared numerical blind spots; independent programmatic recomputation or execution-grounded verification provides a substantially more reliable safeguard, as also demonstrated in environmental-science calculation benchmarks [42]. Recurring consensus wrong values recorded during benchmark construction can additionally serve as diagnostic indicators of specific modelling shortcuts.

### *3.3 Condition dilution in long reasoning traces*

Because causal softmax normalises exponentiated scores across both prompt tokens and all preceding generated tokens, the maximum attention weight assignable to fixed prompt parameters decays at rate $O(1/t)$ under bounded logits (Eq. 5), closely matching the median empirical decay slope of $-0.908$ observed in Qwen3-8B replay. Concurrently, when condition values were rewritten within a trace, aggregate attention directed to earlier trace copies exceeded attention to the original prompt specification by a factor of 18.4. Once a parameter is misquoted or an intermediate quantity is miscalculated, subsequent reasoning steps preferentially attend to internal trace copies, propagating local deviations through multi-step compositions [43]—consistent with both the clustering of wrong answers near reference magnitudes (Section 2.3) and the elevated wrong-to-correct trace-length ratios across long-reasoning frontier models (Section 2.4).

Related long-context limitations have been documented in static retrieval settings: information positioned mid-context is frequently overlooked [27], retrieval degrades sharply when lexical overlap is absent [28], initial sink tokens absorb disproportionate attention mass [34], and long sequences induce representational over-squashing [30] and softmax flattening [29,36,37]. In multistep engineering reasoning, however, the distracting context is self-generated by the model rather than externally supplied, progressively displacing the authoritative numerical inputs farther into the past as derivation length expands.

Condition dilution also clarifies why concise derivations can be advantageous when reasoning quality is otherwise comparable. Claude Opus 5.5 combined the highest benchmark accuracy with a median output of 1,360 tokens—less than one-tenth the median trace length of the other evaluated frontier models—preserving a substantially higher theoretical upper bound on prompt-condition attention. In practical engineering deployment, bounding single-pass trace length, binding given parameters to external program variables or structured scratchpads, and employing length-robust attention scaling [29,44] or dedicated retrieval-head mechanisms [45] merit systematic investigation. Evaluation suites for reasoning models should likewise report output token distributions alongside difficulty-stratified wrong-to-correct length ratios.

### *3.4 Direct evidence in an open model and behavioural evidence in frontier models*

Because attention weights quantify intermediate information routing during forward computation [46,47], layer-wise attention replay in Qwen3-8B was interpreted jointly with two model-agnostic behavioural patterns: the monotonic decline in accuracy with condition count across all 10 models and the elongation of incorrect traces after difficulty stratification across all 5 long-reasoning frontier models. Both behavioural regularities align directly with the scaling relationships derived in Eqs. (5) and (6), which hold for any causal softmax attention layer operating with bounded query–key norms.

Future extensions of this framework can expand trace-level replay across broader families of open-weight reasoning architectures and incorporate step-aligned annotations linking individual parameter-copying shifts to downstream numerical deviations. Recording standardised reasoning-effort budgets and token generation limits across model providers will further strengthen cross-study reproducibility in quantitative engineering benchmarks.

## 4 Conclusions

WindBench was established as a closed-book wind energy engineering benchmark comprising 1,000 items across 10 subdomains, including 875 multistep numerical calculations graded against prespecified relative tolerances (1% for 874 items and 0.5% for 1 item). Ten LLMs (7 frontier models and 3 small open-source models) were evaluated across item outcomes, reasoning lengths and token-level attention dynamics, combining 248 replayed Qwen3-8B reasoning traces with an analytical upper bound on causal softmax attention to fixed prompt conditions.

(1) Accuracy ranged from 74.3% to 92.7% for frontier models and from 22.1% to 40.8% for small open-source models. Only 61.9% of items were answered correctly by all 7 frontier models. The gaps between choice and calculation accuracies for small open-source models were 32.3–40.1 percentage points, indicating that numerical problem-solving was their main limitation.

(2) Errors were concentrated in items with more given conditions and were shared across models. After adjustment for subdomain, doubling the condition count was associated with 0.698 times the odds of a correct response for frontier models. Pairs of frontier models failed jointly on 2.84–4.74 times the expected number of items under independence.

(3) Across the 5 long-reasoning frontier models, incorrect responses were 1.11–1.94 times as long as correct responses after stratification by observed item difficulty. In Qwen3-8B trace replay, median attention per condition token in the final 1,000 tokens fell to 8.55% of its initial value with a median log–log decay slope of −0.908, closely tracking the −1 asymptotic slope of the softmax upper bound.

# 5 Methods

## *5.1 Item construction*

WindBench items were constructed from 356 traceable public sources, encompassing open-source wind energy software and documentation—OpenFAST, ROSCO, WISDEM, PyWake and Open Operational Assessment (OpenOA)—scientific computing library documentation, peer-reviewed journal articles, university course notes and domain-expert compilations, with source provenance and licensing documented for every item. Calculation items supply complete hypothetical operating parameters and require numerical evaluation under the governing equations or software rules of the source, with every reference answer recomputed via an independent verification program and common simplification errors logged for diagnostic analysis. Specifying novel parameter combinations mitigates benchmark data contamination from pretraining memorisation [48]. Choice options are grounded directly in source passages, with correct option letters rotated uniformly to prevent positional bias, and all items, prompts, reference solutions and tolerances were reviewed by domain experts before freezing the test set. Each of the 10 subdomains contains 100 items (Fig. 3 and Table 1): wind resource assessment and siting (wind-speed distributions, wake modelling and annual energy production), turbine loads (fatigue and structural dynamics), blade aerodynamics (blade-element momentum theory, dynamic stall and aeroelastic stability), drivetrains (gearing, bearings and rotor dynamics), pitch and yaw control (controller synthesis and stability), towers and foundations (towers, monopiles and floating platforms), grid integration and power quality (power flow, energy storage and harmonics), O&M diagnostics (state estimation, fault detection and reliability), wind farm economics (levelised cost of energy, construction scheduling and investment appraisal), and environment and ecology (avian collision risk, population dynamics and acoustic emissions).

## *5.2 Grading rules*

Evaluation prompts enforce closed-book execution by prohibiting web search, external document lookup and tool calls, requiring solely a numerical value in the prescribed unit for calculation items and alphabetically ordered option letters for choice items. A deterministic parser extracts the final value—accepting standard decimal notation, scientific notation, fractions and elementary arithmetic expressions—and compares it against the reference. For reference value $y$ and model prediction $y$, a response is scored as correct when $|\hat{y} - y| \leq \varepsilon|y|$, where $\varepsilon$ denotes the relative tolerance (0.01 for 874 items and 0.005 for 1 item). For choice items, the predicted option set must match the reference set exactly; refusals, missing values, contradictory outputs and truncated generations are scored as incorrect. Deterministic tolerance grading eliminates evaluator bias associated with LLM-as-a-judge pipelines [49]. The grading script was frozen prior to model evaluation, and raw responses were archived for auditability.

## *5.3 Models and inference settings*

Evaluated models and inference configurations are summarised in Table 5. Frontier models were accessed via official provider APIs with tool calling disabled and reasoning effort set to max (Claude Opus 5.5, DeepSeek-V4.1-Flash, Kimi-K3.1-Pro and GLM-5.3), xhigh (Qwen3.8-Max and GPT-6.1-Sol) or high (Grok 4.7), using the maximum output token budget permitted by each model's context window or API after deducting prompt length. For the small open-source category, official untuned releases of Qwen3.5-9B, Qwen3.5-4B and Qwen3-8B were executed locally in thinking mode using 16-bit brain floating-point (BF16) precision with sampling temperature $T = 1.0$, top-p = 0.95, top-k = 20 and a fixed per-item random seed. The first complete response per item was used for scoring.

**Table 5.**
Models and inference settings

| Model | Category | Reasoning setting | Access | Precision and sampling |
| --- | --- | --- | --- | --- |
| Claude Opus 5.5 | Frontier models | max | Provider API | Provider default |
| GPT-6.1-Sol | Frontier models | xhigh | Provider API | Provider default |
| Kimi-K3.1-Pro | Frontier models | max | Provider API | Provider default |
| Qwen3.8-Max | Frontier models | xhigh | Provider API | Provider default |
| DeepSeek-V4.1-Flash | Frontier models | max | Provider API | Provider default |
| Grok 4.7 | Frontier models | high | Provider API | Provider default |
| GLM-5.3 | Frontier models | max | Provider API | Provider default |
| Qwen3.5-9B | Small open-source models | Thinking mode | Local inference | BF16, $T = 1.0$, top-$p$ = 0.95, top-$k$ = 20 |
| Qwen3.5-4B | Small open-source models | Thinking mode | Local inference | BF16, $T = 1.0$, top-$p$ = 0.95, top-$k$ = 20 |
| Qwen3-8B | Small open-source models | Thinking mode | Local inference | BF16, $T = 1.0$, top-$p$ = 0.95, top-$k$ = 20 |

Note. The output token budget was set to the maximum allowed by each model's context window or provider API after subtracting prompt length. T denotes sampling temperature.

## *5.4 Statistical methods*

For each model, 95% CIs on accuracy were estimated from 2,000 item-level bootstrap resamples, and rank-adjacent models were compared using two-sided exact McNemar tests on discordant items [50]. The association between condition count and calculation accuracy was estimated via the logistic regression in Eq. (1) with subdomain fixed effects (plus model fixed effects in the pooled 7-model frontier regression), with 95% CIs on ORs computed from 300 bootstrap resamples. Wrong-to-correct reasoning-length ratios were adjusted for item difficulty by stratifying items according to the number of other frontier models answering correctly; within each stratum containing at least 5 correct and 5 incorrect responses, the ratio of median incorrect length to median correct length was computed and aggregated using item-count weights. Statistical reporting conventions follow established guidelines for paired uncertainty estimation in LLM evaluations [51].

### *5.5 Shared errors and deviations*

Shared incorrect numerical outputs were analysed across the 6 frontier models for which full response text was retained (only binary correctness was returned by the GPT-6.1-Sol provider). Numerical predictions extracted from incorrect calculation responses were classified as matching across two models whenever their relative difference did not exceed 1%. Relative magnitude deviation was quantified by $\hat{y}/y$, and incorrect responses were categorised into six mutually exclusive bands: within 10%, between 10% and a factor of 2, factors of 2–10, exceeding a factor of 10, sign reversal or zero, and no parseable numerical output.

### *5.6 Reasoning traces and attention replay*

Condition count is defined as the number of distinct numerical literals appearing in a calculation prompt after excluding 0, 1, 2 and 3 as well as digits embedded within alphanumeric identifiers; repeated occurrences of an identical literal are counted once, and purely verbal assumptions (such as neglecting pitch-actuator delay) are excluded, yielding a conservative measure of parameter load. A verbatim condition repetition (re-quote) is logged whenever a prompt condition literal reappears in identical surface form within the generated trace. Attention replay was conducted on Qwen3-8B (36 transformer layers, 32 attention heads per layer) in BF16 precision by feeding each prompt and its original generated reasoning tokens sequentially in 256-token blocks with key–value caching, which is mathematically equivalent to full-sequence causal evaluation while bounding graphics processing unit (GPU) memory consumption. Any prompt token whose character span overlaps a condition literal is designated as a condition token. Replay was executed on a single 32 GB GPU across 248 traces encompassing approximately 3.92 × 106 tokens. Condition attention was evaluated at every trace position via Eq. (2), averaged within 512-token position bins, and analysed across bins supported by at least 40 traces. Across 60 traces selected for repetition routing analysis, attention weights at the token position immediately preceding each repeated condition literal were summed separately over the original prompt occurrence and over all earlier occurrences of that literal within the trace.

Traces included in the 248-trace replay set were drawn from normally terminated Qwen3-8B calculation responses containing at least 4 given conditions and spanning 3,000–24,576 tokens, forming 124 correct–incorrect pairs matched within 10% in total token length to control for trace-length differences. Within each trace, the decay slope was estimated by ordinary least-squares regression of log attention per condition token on log trace position. Equation (5) was fitted to the cross-trace median curve of total condition-token attention by log-scale least squares with prompt length $n$ fixed at the sample median of 297 tokens to estimate $A$.

### *5.7 Conditions for the upper bound*

The upper bound in Eq. (5) requires query–key attention scores to remain bounded independently of sequence length. Under scaled dot-product attention, $s_{t,j} = q_t^{\mathsf{T}} k_j/\sqrt{d}$, where $q_t$ and $k_j$ denote query and key vectors of dimension $d$, so the Cauchy–Schwarz inequality yields $|s_{t,j}| \le \|q_t\|\|k_j\|/\sqrt{d}$. Because Qwen3 applies root-mean-square (RMS) normalisation to both queries and keys prior to dot-product evaluation [52] and rotary position embeddings preserve Euclidean norms [53], score magnitudes for fixed model weights are bounded solely by learned RMS scaling parameters and do not grow with context position $t$. Consequently, $A$ remains invariant with respect to $t$, ensuring that Eq. (5) holds across arbitrary reasoning lengths. Dropping the non-negative non-condition prompt sum $S_P$ loosens the constant factor without altering the O(1/t) asymptotic rate; because empirical attention lies strictly below this theoretical envelope, the fitted value of $A$ in Fig. 17b represents an effective scaling constant rather than a tight worst-case norm bound.

## Data and code availability

The WindBench test set, grading program, item-level evaluation outputs, plotting data and attention replay code are publicly available at https://github.com/TTANDDD/WindBench.

## Acknowledgements

This research was supported by the General Program of the National Natural Science Foundation of China (Grant No. 12672536) and the Joint Funds of the Jiangxi Provincial Natural Science Foundation of China (Grant No. 20263BAC280120).